%% file: main.tex
\ifdefined\pdftexversion
\fi
\documentclass{article}
\usepackage{iclr2027_conference,times}

\input{math_commands.tex}

\usepackage{url}
\usepackage{graphicx}
\usepackage{capt-of}
\usepackage{booktabs}
\usepackage{amsmath}
\usepackage{amssymb}
\usepackage{amsthm}
\newtheoremstyle{kpe-spaced}
    {12pt} % Space above each theorem or lemma.
    {12pt} % Space below each theorem or lemma.
    {\itshape}
    {}
    {\bfseries}
    {.}
    {.5em}
    {}
\theoremstyle{kpe-spaced}
\newtheorem{theorem}{Theorem}[section]
\newtheorem{lemma}[theorem]{Lemma}
\usepackage{algorithm}
\usepackage{algorithmic}
\usepackage{placeins}
\usepackage{hyperref}
\usepackage{xcolor}
\usepackage{kotex}


\newcommand{\robocasaresult}[2]{#1{\scriptsize\,$\pm$\,#2}}
\newcommand{\suiteresult}[2]{#1 & {\scriptsize $\pm$\,#2}}

\newcommand{\papertitle}{KPE-AC: Kinetic Path Energy for Adaptive Chunking in Vision-Language-Action Models}
\title{\papertitle}

\author{%
  Junhyuk Lee\thanks{These authors contributed equally.} \quad
  Mangyu Kong\footnotemark[1] \quad Sekwon Oh \quad
  Euntai Kim\thanks{Corresponding author.}\\
  Yonsei University
}
\hypersetup{
  pdftitle={\papertitle},
  pdfauthor={Junhyuk Lee, Mangyu Kong, Sekwon Oh, Euntai Kim},
  pdfsubject={Preprint}
}

\iclrfinalcopy
\begin{document}
% Keep unused page space at the bottom instead of stretching content gaps.
\raggedbottom

\maketitle
\lhead{Preprint}

\begin{abstract}
\input{sections/00_abstract}
\end{abstract}

\input{sections/01_introduction}

\input{sections/02_related_work}

\input{sections/03_method}
\input{sections/04_experiments}
\input{sections/05_conclusion}

\bibliography{iclr2027_conference}
\bibliographystyle{iclr2027_conference}

\clearpage
\appendix
\input{sections/11_kpe_uncertainty_proof}
\input{sections/07_algorithm}
\FloatBarrier
\input{sections/06_experiment_appendix}
\input{sections/12_libero_appendix}

\FloatBarrier
\input{sections/14_additional_ablations}

\FloatBarrier
\input{sections/16_empirical_action_uncertainty}
\FloatBarrier
\input{sections/10_kpe_raw_correction_analysis}
\FloatBarrier
\input{sections/09_qualitative_results}
\input{sections/13_real_world_qualitative}
\FloatBarrier
\begin{samepage}
\input{sections/15_limitations}
\end{samepage}
\end{document}

%% file: math_commands.tex
\usepackage{amsmath,amsfonts,bm}

\def\eqref#1{equation~\ref{#1}}
\def\1{\bm{1}}

\DeclareMathAlphabet{\mathsfit}{\encodingdefault}{\sfdefault}{m}{sl}
\SetMathAlphabet{\mathsfit}{bold}{\encodingdefault}{\sfdefault}{bx}{n}

%% file: sections/00_abstract.tex
Action chunking enables a vision-language-action (VLA) policy to predict multiple future actions in a single inference, improving efficiency while maintaining temporal coherence. A main challenge is selecting the execution horizon—that is, how many actions from the generated chunk to execute before querying the policy again. Short horizons allow frequent observation updates and more precise control but require more computation, whereas long horizons reduce inference frequency but delay responses to changes in the environment. Recent works have proposed adaptive execution-horizon selection methods, but this problem is still underexplored. In this work, we look inside the generation process of a single action chunk to guide adaptive action chunking. Inspired by Kinetic Path Energy analysis in image generation, we introduce Kinetic Path Energy-guided Adaptive Chunking (KPE-AC). 
We adapt KPE to action generation by measuring deviations from constant-velocity transport, yielding correction KPE. We analyze how this energy reflects uncertainty in future actions and leverage it to determine how many actions to execute. Beyond looking inside a single action chunk, we assess Cross-Chunk Consistency (CCC) by comparing actions predicted for the same future time steps in the previous and current action chunks. CCC adjusts the execution horizon while leaving the predicted actions unchanged. Experiments in simulation and real-world manipulation demonstrate the effectiveness of KPE-AC across multiple flow-based VLA backbones.
Project materials are available at \href{https://crkdljh.github.io/KPE-AC/}{\nolinkurl{crkdljh.github.io/KPE-AC/}}.

%% file: sections/01_introduction.tex
\section{Introduction}

Building on advances in vision-language models (VLMs), vision-language-action (VLA) models bring visual-language understanding into robot control and show strong performance across a range of manipulation tasks \citep{rt22023,openvla2024,octo2024,pi02024,pi052025}. Recent VLAs leverage action chunking: the policy predicts a sequence of future actions and executes multiple actions before replanning. This reduces policy queries and helps produce smooth, temporally consistent motion \citep{act2023,diffusionpolicy2023,pi02024}. Action chunking thus involves both predicting a sequence and deciding how much of it to execute. The execution horizon determines how long the robot follows its current plan before incorporating new observations. However, many VLA policies execute a fixed number of actions before querying the policy again \citep{octo2024,pi02024,pi052025,grootn12025,openvlaoft2025,smolvla2025}.

Choosing a fixed execution horizon creates a clear trade-off. Short horizons provide frequent feedback for precise control but require more policy queries. Long horizons reduce inference frequency but delay responses to environmental changes. The preferred horizon also changes during a task: simple movements permit longer execution, whereas precise interactions require more frequent replanning. Motivated by this trade-off associated with fixed execution horizons,  recent methods adapt the horizon at inference time. Adaptive Action Chunking (AAC) estimates action entropy from multiple stochastic action chunks generated under the same observation \citep{aac2026}, while AutoHorizon uses action self-attention to estimate how far the policy's predictions remain reliable \mbox{\citep{autohorizon2026}}. These methods, however, offer limited performance gains, and AAC incurs additional inference cost from generating multiple action chunks at each query. To address these limitations, we take a different perspective. \textit{We look inside the generation process of a single action chunk} and leverage predicted velocities during denoising to guide execution-horizon selection.

In flow-based VLAs, the action expert gradually transforms noise into an action chunk through a sequence of velocity-guided denoising steps \citep{flowmatching2022,pi02024,pi052025}. The predicted velocities describe the updates to each future action along the way, providing a view of how the final prediction is formed. Inspired by Kinetic Path Energy (KPE) analysis in image generation \citep{kpe2026,enfopath2025}, we adopt KPE in the action generation domain, using the energy accumulated along the denoising path to guide execution-horizon selection.

Directly applying raw KPE to action generation, however, can be misleading. A large displacement from the initial noise to the final action produces a large KPE value even when generation proceeds at a constant velocity. We therefore measure how much each action's predicted velocity deviates from its average over the generation process and refer to it as \textbf{Correction KPE}. We investigate this energy under a conditional Gaussian model to show how its expected value relates to action uncertainty. We also consider when these corrections occur. Early in generation, the model forms an initial action sequence from noise, while later updates refine the details of that sequence. We therefore focus on late-stage corrections to quantify the stability of action predictions. Experiments with a pre-trained VLA demonstrate a positive association between late correction energy and variation across independent predictions under the same observation. These findings support using late correction energy to choose the execution horizon.

Beyond looking inside a single action chunk, we assess \textbf{Cross-Chunk Consistency (CCC)} between consecutive plans. Even when the current chunk exhibits small late-stage corrections, its predictions may differ substantially from the previous plan. Correction energy does not directly measure this disagreement, since it only examines the current generation. So we compare actions predicted for the same future time steps across the two chunks and use CCC to adjust the execution horizon. Larger differences shorten the horizon and prompt earlier observation updates, while the predicted actions remain unchanged.

\begin{figure}[t]
    \centering
    \includegraphics[width=\textwidth]{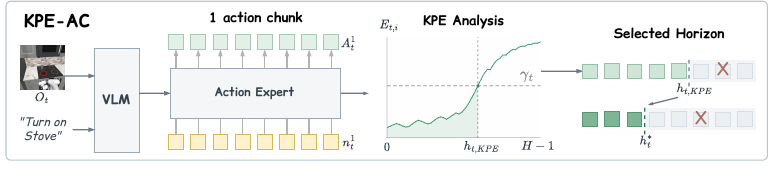}
    \caption{\textbf{Overview of our KPE-AC}. We look inside the generation process of a single action chunk and leverage late-stage correction KPE energy to select a candidate execution horizon.}
    \label{fig:kpe_ac_overview}
\end{figure}

We evaluate KPE-AC on RoboCasa \citep{robocasa2024}, LIBERO \citep{libero2023}, and a real-world environment. KPE-AC achieves 49.62\% success across 28 RoboCasa tasks with $\pi_{0.5}$, outperforming the evaluated adaptive baselines. It also improves success across $\pi_0$, $\pi_{0.5}$, and GR00T N1.5 on LIBERO and over fixed-horizon baselines in real-world Pick-and-Place and Target Placement.

%% file: sections/02_related_work.tex
\section{Related Work}

\paragraph{Vision-Language-Action Models.}
VLA models connect vision-language understanding to robot control through different action formulations. RT-2 and OpenVLA predict discrete action tokens from pretrained VLMs \citep{rt22023,openvla2024}. Diffusion Policy generates continuous action sequences through denoising \citep{diffusionpolicy2023}, while $\pi_0$, $\pi_{0.5}$, and GR00T N1 use flow-based action experts conditioned on VLM representations \citep{pi02024,pi052025,grootn12025}. X-VLA further supports policy sharing across robots through embodiment-specific soft prompts \citep{xvla2026}. At execution time, ACT and RTC maintain continuity between chunks through temporal ensembling and action inpainting, respectively \citep{act2023,rtc2025}, while REMAC combines masked action training with prefix-preserved sampling \mbox{\citep{remac2026}}. Our method focuses on selecting the execution horizon from the action expert's generation dynamics without further training.

\paragraph{Adaptive Action Chunking.}
Action chunking generates a sequence of future actions, while the execution horizon specifies how many actions to execute before observing and replanning. To balance continuity with responsiveness to new observations, BID uses backward coherence with the previous plan to help select among candidate trajectories \citep{bid2024}, while SGAC combines self-guidance from past observations with selective action updates \citep{sgac2025}. Other methods adapt the execution horizon directly. AAC selects this horizon using action entropy estimated from multiple chunks generated under the same observation, at the cost of additional sampling \citep{aac2026}. AutoHorizon estimates the execution horizon from action-token self-attention \citep{autohorizon2026}. Adaptive Action Acceptance ($A^3$) selects a representative chunk from multiple samples and verifies its executable prefix through conditional re-decoding \citep{a3commitment2026}. KPE-AC instead utilizes velocities already computed during a single generation and uses CCC to adjust the execution horizon, without re-decoding or modifying the predicted actions.

\paragraph{Flow Matching and Kinetic Path Energy.}
Flow matching and rectified flow learn transport paths from noise to data \citep{flowmatching2022,tong2024otcfm,rectifiedflow2022}. Kinetic-energy objectives have been studied for generative transport, neural ODEs, and stochastic policies \citep{shaul2023kinetic,finlay2020kinetic,neklyudov2023action,flac2026}. In image generation, KPE relates trajectory energy to semantic quality and local data density \citep{enfopath2025,kpe2026}, while FlowGuard uses velocity changes to assess generation reliability \citep{flowguard2025}. We adapt this perspective to robot actions by measuring deviations from constant-velocity transport and using late-stage correction energy for execution-horizon selection.

%% file: sections/03_method.tex
\section{Preliminaries}
\label{sec:method}
\providecommand{\vect}[1]{\boldsymbol{#1}}
\subsection{Flow-based VLA}
\label{sec:flow_vla}

Flow-based VLA models use a vision-language model (VLM) to extract vision-language features $\mathbf{c}_t$ and a flow-matching action head $v_\theta$ to generate robot actions \citep{pi02024,pi052025}. At timestep $t$, a ground-truth action chunk is defined as $\mathbf{A}_t = \{\mathbf{a}_t, \mathbf{a}_{t+1}, \ldots, \mathbf{a}_{t+H-1}\} \in \mathbb{R}^{H \times D}$, where $H$ is the action chunk length and $D$ is the action dimension. During training, we sample a flow-matching timestep $\tau \in [0,1]$ and noise $\boldsymbol{\epsilon} \sim \mathcal{N}(\mathbf{0},\mathbf{I})$. The noised action chunk is computed as $\mathbf{A}_t^\tau = \tau\mathbf{A}_t + (1-\tau)\boldsymbol{\epsilon}$. Conditioned on the vision-language features $\mathbf{c}_t$ and, when available, the robot state $\mathbf{s}_t$, the action head $v_\theta(\mathbf{A}_t^\tau,\tau,\mathbf{c}_t,\mathbf{s}_t)$ learns to predict the target velocity $\mathbf{A}_t-\boldsymbol{\epsilon}$ by minimizing the flow-matching loss \citep{flowmatching2022,aac2026}:
\begin{equation}
    \mathcal{L}_{\mathrm{FM}}(\theta)
    =
    \mathbb{E}
    \left[
        \left\|
        v_\theta(\mathbf{A}_t^\tau,\tau,\mathbf{c}_t,\mathbf{s}_t)
        - (\mathbf{A}_t-\boldsymbol{\epsilon})
        \right\|_F^2
    \right].
    \label{eq:flow_objective}
\end{equation}
At inference time, the model starts from random noise $\mathbf{A}_t^0 \sim \mathcal{N}(\mathbf{0},\mathbf{I})$ and generates an action chunk through $K$ iterative denoising steps. Using forward Euler integration with $\Delta\tau=1/K$, each step updates the action chunk as
\begin{equation}
    \mathbf{A}_t^{\tau+\Delta\tau}
    =
    \mathbf{A}_t^\tau
    +
    \Delta\tau\,
    v_\theta(\mathbf{A}_t^\tau,\tau,\mathbf{c}_t,\mathbf{s}_t).
    \label{eq:flow_sampling}
\end{equation}
The final output $\mathbf{A}_t^1$ is an action chunk of length $H$. Many existing VLA policies execute the first $h$ actions from each chunk before querying the policy again, where the execution horizon $h \leq H$ is fixed in advance \citep{pi02024,openvlaoft2025}. Longer horizons reduce policy queries but limit responsiveness, while shorter horizons enable more precise control through frequent observations at a higher computational cost.

\subsection{Kinetic Path Energy in Image Generation}
\label{sec:kpe_prelim}

Recent work on image generation examines flow matching through kinetic energy and optimal transport \citep{shaul2023kinetic,tong2024otcfm,kpe2026}. In this view, a sample is treated as a particle moving from noise to data under a learned velocity field. Rather than examining only the final image, Kinetic Path Energy (KPE) measures the accumulated kinetic effort along its generation trajectory \citep{kpe2026}. For a sampling trajectory $\mathbf{x}^\tau$, KPE is defined as
\begin{equation}
    E_{\mathrm{KPE}}
    =
    \frac{1}{2}
    \int_0^1
    \left\|
        v_\theta(\mathbf{x}^\tau,\tau)
    \right\|_2^2
    \,\mathrm{d}\tau,
    \label{eq:kpe_definition}
\end{equation}
where we adopt the convention of unit mass ($m=1$), standard in the free-particle action formulation \citep{goldstein2002}. In image generation, \citet{kpe2026} show that higher KPE is associated with clearer class-specific features and lower local support in representation space. Their empirical flow-matching analysis also links excessive late-stage energy to memorization, indicating that higher energy does not always imply better generation. We bring this kinetic perspective from image generation to action generation, examining how each future action changes during denoising.

\section{Adaptive Chunking with Single Action Generation}

\begin{figure}[!t]
    \centering
    \includegraphics[width=0.9\textwidth]{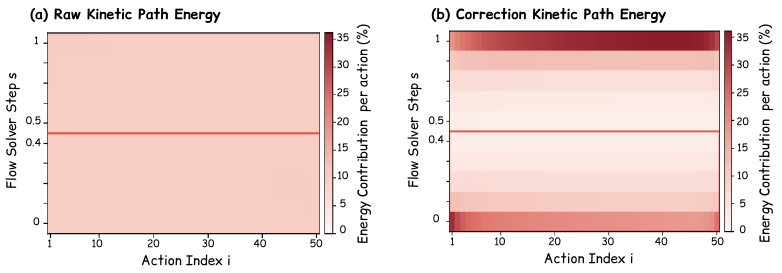}
    \caption{\textbf{KPE distributions.} Raw KPE (a) and correction KPE (b) across action positions and denoising steps. Values show the percentage of each action's total energy contributed by each step, averaged over RoboCasa rollouts. The red horizontal line separates the first and final five denoising steps.}
    \label{fig:kpe_analysis}
    \label{fig:kpe_anal}
\end{figure}

\subsection{Kinetic Path Energy in Vision-Language-Action Models}
\label{sec:kpe_vla}

We extend the kinetic perspective from image generation to action generation in flow-based VLA models. Using KPE for horizon selection raises two questions: \textit{(1) Can KPE be used directly to guide action execution?} and \textit{(2) Which denoising steps should we examine?}

\paragraph{From raw KPE to correction energy.}
KPE measures the total kinetic effort along a generation trajectory \citep{kpe2026}. However, even a straight, constant-velocity path can have high KPE when the initial noise and final action are far apart. To separate this overall displacement from deviations along the path, we adopt the constant-velocity reference used in rectified flow \citep{rectifiedflow2022}. For each future action $i$, this reference is its mean velocity over the full trajectory, $\bar{\mathbf{v}}_{t,i}=\int_0^1\mathbf{v}_{t,i}^{\tau}\,\mathrm{d}\tau$. It represents constant-velocity motion between the same endpoints. We subtract this reference and define the correction energy as
\begin{equation}
    E_{t,i}^{\mathrm{corr}}
    =
    \frac{1}{2}
    \int_0^1
    \left\|
        \mathbf{v}_{t,i}^{\tau}
        -\bar{\mathbf{v}}_{t,i}
    \right\|_2^2
    \,\mathrm{d}\tau,
    \label{eq:action_correction_kpe}
\end{equation}
where $\mathbf{v}_{t,i}^{\tau}$ is the predicted velocity of action $i$ at denoising time $\tau$. Figure~\ref{fig:kpe_analysis} shows that raw energy is distributed almost uniformly across denoising steps, while correction energy reveals larger deviations at the beginning and end of generation. Additional examples are provided in Appendix~\ref{sec:matched-kpe-analysis}.

\paragraph{Relation to action uncertainty.}
Even under the same observation, a flow-based VLA produces different action predictions from different initial noise samples. The variation of these predictions describes the action uncertainty we seek to capture. Correction energy represents this variation across predictions relative to the changes made within a single generation. To examine this relationship, consider a scalar action $a\mid o\sim\mathcal{N}(\mu,\sigma^2)$, where $\sigma$ measures the spread of possible actions. Under the independent noise--action interpolation in Section~\ref{sec:flow_vla} and the optimal flow-matching velocity field, subtracting the trajectory's mean velocity removes the contribution of $\mu$. The remaining correction energy, integrated over the full trajectory, satisfies
\begin{equation}
    \mathbb{E}_{\xi}\left[E^{\mathrm{corr}}\mid o\right]
    =
    \left(1-\frac{\pi}{4}\right)\sigma,
    \qquad \xi\sim\mathcal{N}(0,1),
    \label{eq:correction_uncertainty}
\end{equation}
Thus, in this Gaussian setting, greater action uncertainty leads to higher correction energy in expectation. The full derivation is provided in Theorem~\ref{thm:kpe-uncertainty} of Appendix~\ref{sec:kpe-uncertainty-proof}. We test this connection in a trained VLA by measuring action uncertainty across 32 independent predictions under the same observation. Correction energy from a separate, single generation identifies the top 20\% most variable action positions with an AUROC of $0.601$, above the random-ranking reference of $0.5$ (Appendix~\ref{sec:kpe-uncertainty-empirical}, Figure~\ref{fig:correction-kpe-uncertainty}). This supports using within-chunk energy differences as a relative uncertainty signal for execution.

\paragraph{Focusing on late denoising.}
To use correction energy for horizon selection, we also consider when the corrections occur. Early in denoising, the model is still forming an action sequence from noise, so substantial corrections can arise while constructing the initial prediction. Later corrections occur as the sequence approaches the final actions that will be executed. This motivates focusing on the adjustments made during the final stage of generation. Figure~\ref{fig:kpe_analysis}(b) shows that correction energy rises again near the end of denoising, revealing these late adjustments. We accumulate their energy as
\begin{equation}
    E_{t,i}^{\mathrm{late}}
    =
    \frac{1}{2}
    \int_{\tau_{\mathrm{L}}}^{1}
    \left\|
        \mathbf{v}_{t,i}^{\tau}
        -
        \bar{\mathbf{v}}_{t,i}
    \right\|_2^2
    \,\mathrm{d}\tau,
    \label{eq:action_late_kpe}
\end{equation}
where $\tau_{\mathrm{L}}$ marks the start of the late-denoising interval. The full-path mean remains the reference, so the resulting action-wise profile measures late corrections relative to the complete noise-to-action transport. We evaluate these two choices separately by comparing alternative velocity references in Appendix~\ref{sec:velocity-reference-ablation} and accumulation windows in Appendix~\ref{sec:denoising-window-ablation}.

\begin{figure}[t]
    \centering
    \includegraphics[width=\textwidth]{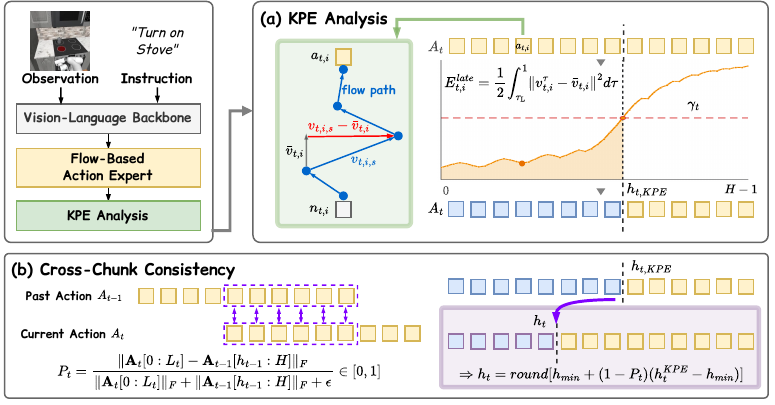}
    
        \caption{\textbf{KPE-guided adaptive action chunking.} KPE measures action-wise correction relative to direct transport in one flow generation and selects a candidate horizon $h_t^{\mathrm{KPE}}$. CCC compares the time-aligned overlap of consecutive chunks to adjust this horizon to $h_t$, leaving the predicted actions unchanged.}
    \label{fig:kpe_ac_method}
\end{figure}

\subsection{Adaptive Action Chunking with Kinetic Path Energy}
\label{sec:kpe_chunking}

We use the late-correction energy $E_{t,i}^{\mathrm{late}}$ as a signal of action uncertainty to determine how many actions to execute. We compare energies within a single action chunk using an adaptive threshold $\gamma_t$, and execute the chunk up to, but not including, the first action whose energy exceeds this threshold. To define this threshold, we compute the maximum KPE energy $E_t^{\max}$ and the mean KPE energy $\bar{E}_t$ over a single action chunk $\mathbf{A}_t^1$. We define their difference as $\Delta_t=E_t^{\max}-\bar{E}_t$ and use it to adjust the threshold relative to the mean energy:
\begin{equation}
    \gamma_t =
    \begin{cases}
        \displaystyle
        \bar{E}_t
        \left(1+\frac{\Delta_t}{E_t^{\max}}\right),
        & E_t^{\max}>0,\\
        0, & \text{otherwise}.
    \end{cases}
    \label{eq:kpe_adaptive_threshold}
\end{equation}
This threshold accounts for the mean correction KPE energy of the chunk while remaining between its mean and maximum energies. We then select the candidate execution horizon as
\begin{equation}
    h_t^{\mathrm{KPE}}
    =
    \begin{cases}
        \min\{i\in\mathcal{I}:
        E_{t,i}^{\mathrm{late}}>\gamma_t\},
        & \text{if such an index exists},\\
        H, & \text{otherwise},
    \end{cases}
    \label{eq:kpe-candidate-horizon}
\end{equation}
where $\mathcal{I}=\{h_{\min},\ldots,H-1\}$ is the candidate range and $h_{\min}$ is the minimum execution horizon. If no action exceeds the threshold, we retain the full chunk as the candidate execution horizon.

\subsection{Cross-Chunk Consistency}
\label{sec:ccc}

Correction KPE energy provides a signal of action uncertainty within a single generation process. However, this internal view does not directly capture how predictions change across observations. Prior work uses comparisons between old and new predictions to guide plan updates \citep{sgac2025} and emphasizes continuity across chunks and alignment with current observations \citep{rtc2025,remac2026}. We therefore introduce Cross-Chunk Consistency (CCC) to complement correction KPE energy with a signal of temporal uncertainty across generations.

Here, $t$ indexes successive policy queries, and $\mathbf{A}_{t-1}$ denotes the chunk generated at the preceding query. At query $t$, we compare actions predicted for the same future time steps in the previous and current chunks. After executing $h_{t-1}$ actions from the previous chunk, the overlapping interval has length $L_t=H-h_{t-1}$. For $L_t>0$, we define the aligned blocks as $\mathbf{A}_{t-1}[h_{t-1}:H]$ and $\mathbf{A}_t[0:L_t]$. We measure their difference across the entire overlapping interval using
\begin{equation}
    P_t =
    \frac{
        \left\|
        \mathbf{A}_t[0:L_t]
        -
        \mathbf{A}_{t-1}[h_{t-1}:H]
        \right\|_F
    }{
        \left\|\mathbf{A}_t[0:L_t]\right\|_F
        +
        \left\|\mathbf{A}_{t-1}[h_{t-1}:H]\right\|_F
        + \epsilon
    }.
    \label{eq:ccc_score}
\end{equation}
where $\epsilon>0$ ensures numerical stability. This normalization gives $P_t\in[0,1]$, with larger values indicating less consistent predictions across the two chunks. If no previous chunk or no overlapping interval is available, we set $P_t=0$.

We use $P_t$ to adjust the execution horizon rather than modify the generated actions. Specifically, the final horizon is $h_t=\operatorname{round}\!\left[h_{\min}+(1-P_t)(h_t^{\mathrm{KPE}}-h_{\min})\right]$. Consistent predictions preserve the KPE candidate horizon, whereas larger differences shorten it toward $h_{\min}$, allowing the policy to observe and replan sooner. In this way, correction KPE energy and CCC guide execution through within-generation corrections and cross-chunk prediction changes, respectively. Algorithm~\ref{alg:kpe-all-overlap} in Appendix~\ref{sec:inference-procedure} summarizes the online procedure.

\FloatBarrier

%% file: sections/04_experiments.tex
\section{Experiments}
\label{sec:experiments}

Our experiments examine four questions: \textit{(1) Can KPE-AC improve task success using a single generated action chunk per query? (2) Do these benefits transfer across flow-based VLA backbones? (3) Does adaptive execution improve real-world manipulation? (4) What do KPE and CCC each contribute to horizon selection?} We evaluate success and inference demand on RoboCasa, transfer across three VLA backbones on LIBERO, and physical manipulation on an SO-101 robot, followed by component and energy-signal ablations.

\subsection{Simulation Experiments}
\label{sec:robocasa-results}

\paragraph{Benchmark.}
We evaluate $\pi_{0.5}$ on 28 RoboCasa tasks~\citep{robocasa2024,pi052025}, comparing KPE-AC with execution horizons $h\in\{5,10,30,50\}$, AAC with 20 candidates per query~\citep{aac2026}, and AutoHorizon~\citep{autohorizon2026}. We also include a random-horizon control matched to KPE-AC's selected-horizon distribution. All methods share the same checkpoint and are evaluated with three environment seeds and 50 episodes per task and seed. The four task groups contain seven tasks each, giving them equal weight in the overall score. Evaluation and compute details are in Appendices~\ref{sec:robocasa-evaluation} and~\ref{sec:inference-compute}.

\input{tables/1_robocasa_main_n50}

\paragraph{Results.}
Table~\ref{tab:robocasa-success-n50} reveals different execution needs across task groups, with no single fixed horizon performing best in every group. Neither the shortest nor the longest horizon is best in any group, indicating that more frequent observations alone do not ensure better execution. KPE-AC achieves the highest mean overall success, $49.62$\%, exceeding AAC and AutoHorizon by 7.41 and 3.72 percentage points, respectively. It also exceeds the strongest tested fixed horizon ($h=30$, 48.68\%) without a separate search for the execution length. The 2.68-point gain over the random-horizon control supports conditioning execution on the current predictions beyond matching the overall horizon distribution. Together, these comparisons show that signals from a single generation provide useful guidance for adaptive execution.

\paragraph{Horizon Selection and Inference Demand.}
Adaptive execution changes both the frequency of policy queries and the work performed at each query. Each AAC query generates 20 candidates, whereas KPE-AC and AutoHorizon generate one. The rollout measurements in Table~\ref{tab:rollout-efficiency} show that KPE-AC achieves higher success than AAC with fewer generated chunks and lower policy time per environment step. Compared with AutoHorizon, it executes shorter prefixes and queries more frequently, obtaining higher success with more opportunities for observation updates. Within each query, reusing the denoising velocities and the previous chunk adds only 1.30 ms, approximately 1\% of the base policy latency (Table~\ref{tab:runtime-overhead}). Appendix~\ref{sec:inference-compute} details these measurements alongside the FLOP estimates.

\begin{figure}[t]
    \centering
    \includegraphics[width=\textwidth]{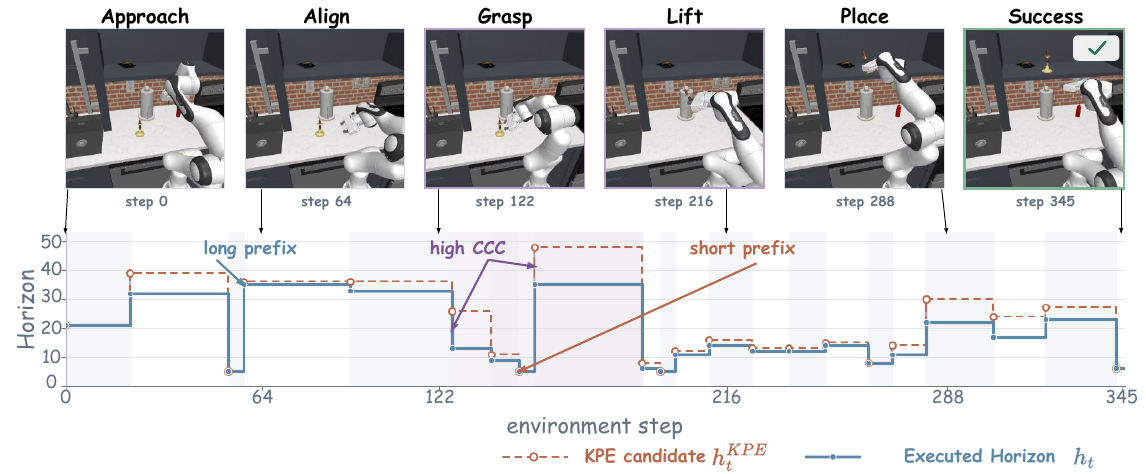}
    \caption{Horizon adaptation during a \texttt{PickPlaceCounterToCabinet} rollout. Top: observations. Bottom: KPE candidate (orange) and executed (blue) horizons.}
    \label{fig:qualitative-rollout}
\end{figure}

The average execution length summarizes decisions that vary during a task. Figure~\ref{fig:qualitative-rollout} illustrates this variation within a single \texttt{PickPlaceCounterToCabinet} rollout, where KPE-AC selects both short and long prefixes. When the KPE candidate and executed horizons coincide, CCC retains the candidate; when they separate, disagreement between consecutive plans brings the next observation forward. These changes illustrate how corrections within the current generation and consistency across observations jointly determine when the policy replans.

\subsection{Transfer Across Flow-Based VLAs}
\label{sec:backbone-transfer}

\paragraph{Backbones and Evaluation.}
We evaluate $\pi_0$, $\pi_{0.5}$, and GR00T N1.5~\citep{pi02024,pi052025,grootn12025} on LIBERO's Spatial, Object, Goal, and Long suites~\citep{libero2023}. Transfer here means reusing the execution rule on existing policies, without training a horizon predictor for each backbone. To isolate the effect of execution strategy, we reproduce all baselines, including AAC and AutoHorizon, using the same checkpoint and evaluation protocol as KPE-AC within each backbone. The native chunk lengths are 50, 10, and 16 for $\pi_0$, $\pi_{0.5}$, and GR00T, respectively; their default fixed horizons are 5, 5, and 16. All three adaptive methods share the bounds $2\leq h\leq H$, where $H$ is the native chunk length, and AAC and AutoHorizon use the selector settings from their official implementations. Each suite contains 10 tasks, evaluated with 3 seeds and 50 episodes per task and seed, totaling 6,000 episodes per method and backbone. We report the mean and sample standard deviation across seeds. Checkpoint details and a separate comparison with published results under their original settings are provided in Appendix~\ref{sec:libero-appendix}.

\input{tables/2_libero_main}

\paragraph{Transfer Across Backbones.}
Table~\ref{tab:libero-backbone-transfer} shows that KPE-AC achieves the highest mean success rate among the compared methods in all twelve backbone--suite combinations. AAC and AutoHorizon improve some settings but fall below their fixed-horizon baselines in others. For $\pi_0$ and $\pi_{0.5}$, KPE-AC's gains over the default fixed horizons are larger on Goal and Long than on Spatial and Object, extending the benefit to suites with more room for improvement. The gains across these backbones support using the same execution rule with different policy architectures and native chunk lengths.

To assess performance beyond the default horizons, we also sweep fixed execution lengths under the same evaluation conditions (Table~\ref{tab:libero-fixed}, Appendix~\ref{sec:libero-fixed-horizons}). The strongest fixed length varies across backbones and suites: for $\pi_0$, $h=10$ gives the highest fixed-horizon overall success, while $h=25$ performs best on Long. KPE-AC remains close to the strongest fixed setting overall on $\pi_0$ and achieves the highest mean overall success on $\pi_{0.5}$ and GR00T. Thus, its performance remains competitive across the evaluated settings without selecting a fixed length for each backbone or suite.

\subsection{Real-World Experiments}
\label{sec:realworld-results}

\paragraph{Tasks and Fine-Tuning.}
We evaluate Pick-and-Place (T1) and Target Placement (T2) on an SO-101 robot. T1 requires placing the instructed object into a receptacle; T2 requires placement within a marked region at a specified orientation. Success requires the target condition to remain satisfied after release. Each task uses a separate $\pi_{0.5}$ policy fine-tuned on 48 demonstrations, with 12 additional demonstrations held out for validation. We compare KPE-AC with fixed horizons $h\in\{10,30,50\}$ and AutoHorizon, using the same task-specific checkpoint and evaluation conditions. Each method receives 20 trials per T1 object (banana, box, and beans), and 24 in-distribution (ID) and 12 out-of-distribution (OOD) trials for T2, with OOD locations excluded from training. Task averages pool all trials: T1 weights the three objects equally, while T2 weights the ID rate twice as heavily as the OOD rate. Training, evaluation details, and example rollouts are in Appendix~\ref{sec:realworld-task-images}.

\input{tables/3_real_world_results}

\paragraph{Adaptive Execution on the Robot.}
Table~\ref{tab:realworld-results} shows that KPE-AC achieves the highest success rate across all three Pick-and-Place objects and both Target Placement splits, outperforming the fixed-horizon and AutoHorizon baselines. The preferred fixed horizon varies with the setting: $h=30$ performs best on banana placement, whereas $h=50$ performs best on box placement. On Target Placement, $h=50$ is strongest in distribution, while $h=30$ is strongest at held-out locations. KPE-AC improves on each without selecting a fixed horizon for the object or location split. Its advantage in both ID and OOD trials supports the effectiveness of adaptive execution in real-world manipulation, including the evaluated spatial variations outside training.

\subsection{Ablation Studies and Analysis}
\label{sec:ablations}

% \paragraph{Controlled Comparisons.}
We use the same $\pi_{0.5}$ checkpoint and three-seed RoboCasa protocol as in Section~\ref{sec:robocasa-results}, with 50 episodes per task and seed. KPE only executes the corrected late-KPE candidate without CCC adjustment. CCC only applies the CCC rule with $h_t^{\mathrm{KPE}}=H=50$ and $h_{\min}=5$, executing five actions whenever no overlap is available (Appendix~\ref{sec:component-ablation-protocol}). The full method combines both signals.

\input{tables/4_component_ablation}

\paragraph{Contributions of KPE and Cross-Chunk Consistency.}
Both single-signal variants improve all four task groups over the $h=5$ baseline (Table~\ref{tab:robocasa-component-ablation}). Combining them achieves the highest mean overall success of 49.62\%, matching or exceeding both variants in every group. Removing KPE reduces overall success by 4.10 percentage points, while removing CCC reduces it by 2.43 points. These comparisons support the complementary roles of the signals: correction energy guides execution within the current chunk, while consistency across consecutive plans provides an additional basis for earlier replanning. The benefit of KPE therefore appears directly in task success when CCC is held fixed.

\paragraph{Energy Definition and Velocity Reference.}
Having established the benefit of combining KPE and CCC, we examine which properties of the energy signal support execution. Subtracting the full-path mean velocity improves overall success over raw late KPE by 2.07 percentage points with the window and CCC adjustment held fixed (Table~\ref{tab:robocasa-kpe-signal-ablation}). We then compare the full-path mean with late-window mean, terminal, and projection references (Appendix~\ref{sec:velocity-reference-ablation}). The full-path mean outperforms the late-window mean and terminal references on all three LIBERO backbones and on RoboCasa. These results support measuring late corrections against a reference that represents the complete generation trajectory.

\paragraph{Sensitivity to Initial Noise.}
Because energy from a single generation also depends on its initial noise, we evaluate normalization by each action position's squared initial-noise magnitude. The original energy achieves higher mean overall success on all three LIBERO backbones and on RoboCasa (Appendix~\ref{sec:noise-normalization-ablation}). This complements the adaptive threshold's invariance to a common energy scale: relative energies within the current chunk provide useful execution guidance without per-action noise normalization.

\paragraph{Denoising Window.}
Finally, we vary the portion of the trajectory used to accumulate correction energy. All variants retain ten denoising updates and the same execution bounds and CCC rule, isolating the effect of the accumulation window. Among Late-3, Late-5, Late-7, and Full-10, Late-5 achieves the highest mean overall success (Table~\ref{tab:robocasa-denoising-window-ablation}), with Late-7 and Full-10 within one percentage point. This supports our choice of the final five steps, which follow the low-energy region separating early and late corrections in Figure~\ref{fig:kpe_analysis}. The comparison and interval definitions are provided in Appendix~\ref{sec:denoising-window-ablation}.

\FloatBarrier

%% file: tables/1_robocasa_main_n50.tex
\begin{table}[t]
\centering
\begin{minipage}{\linewidth}
\vspace{0pt}
\centering
\small
\setlength{\tabcolsep}{2.5pt}
\begin{tabular}{@{}lrrrrr@{}}
\toprule
& \multicolumn{5}{c}{Success Rate (\%) $\uparrow$} \\
\cmidrule(lr){2-6}
Method & Relocation & Container & Rotation & Button & Overall \\
\midrule
\multicolumn{6}{l}{\emph{Fixed horizon}} \\
$\pi_{0.5}$ ($h=5$) & \robocasaresult{54.10}{0.87} & \robocasaresult{46.48}{0.72} & \robocasaresult{40.38}{5.67} & \robocasaresult{22.38}{2.14} & \robocasaresult{40.83}{1.16} \\
$\pi_{0.5}$ ($h=10$) & \robocasaresult{\underline{60.67}}{2.75} & \robocasaresult{52.29}{0.76} & \robocasaresult{\textbf{46.38}}{3.06} & \robocasaresult{29.24}{2.92} & \robocasaresult{47.14}{1.04} \\
$\pi_{0.5}$ ($h=30$) & \robocasaresult{59.90}{3.00} & \robocasaresult{57.76}{1.03} & \robocasaresult{44.57}{3.48} & \robocasaresult{\textbf{32.48}}{2.75} & \robocasaresult{\underline{48.68}}{0.97} \\
$\pi_{0.5}$ ($h=50$) & \robocasaresult{52.76}{1.47} & \robocasaresult{56.67}{1.44} & \robocasaresult{39.81}{0.59} & \robocasaresult{26.38}{1.86} & \robocasaresult{43.90}{0.46} \\
\midrule
\multicolumn{6}{l}{\emph{Adaptive horizon}} \\
AAC ($N=20$) & \robocasaresult{52.57}{2.00} & \robocasaresult{54.29}{3.37} & \robocasaresult{36.67}{1.67} & \robocasaresult{25.33}{1.00} & \robocasaresult{42.21}{0.19} \\
AutoHorizon & \robocasaresult{54.57}{1.43} & \robocasaresult{58.29}{1.48} & \robocasaresult{38.86}{2.23} & \robocasaresult{\underline{31.90}}{2.92} & \robocasaresult{45.90}{1.34} \\
Random horizon$^\dagger$ & \robocasaresult{55.94}{1.05} & \robocasaresult{\underline{58.54}}{2.93} & \robocasaresult{42.81}{1.30} & \robocasaresult{30.48}{5.04} & \robocasaresult{46.94}{1.98} \\
\textbf{KPE-AC (ours)} & \robocasaresult{\textbf{61.52}}{2.92} & \robocasaresult{\textbf{61.33}}{0.66} & \robocasaresult{\underline{44.95}}{2.46} & \robocasaresult{30.67}{4.36} & \robocasaresult{\textbf{49.62}}{1.20} \\
\bottomrule
\end{tabular}
\caption{\textbf{Success rates (\%) on 28 RoboCasa tasks.} Entries report mean $\pm$ SD across three environment seeds, with 50 episodes per task and seed. $h$ denotes the execution horizon. $^\dagger$At each query, the control independently samples from a fixed histogram of KPE-AC's selected horizons pooled over successful and failed rollouts, without conditioning on the current observation. \textbf{Bold} and \underline{underlined} means mark the best and second-best results per column.}
\label{tab:robocasa-success-n50}
\end{minipage}
\end{table}

%% file: tables/2_libero_main.tex
\begin{table*}[t]
\centering
\caption{\textbf{Backbone transfer on LIBERO.} Success rates (\%) are mean $\pm$ sample SD across three environment seeds, with 50 episodes per task and seed. Baselines use fixed horizons of 5, 5, and 16 for $\pi_0$, $\pi_{0.5}$, and GR00T N1.5, respectively. \textbf{Bold} and \underline{underlined} means mark the best and second-best results within each backbone and suite.}
\label{tab:libero-backbone-transfer}
\small
\setlength{\tabcolsep}{3.5pt}
\renewcommand{\arraystretch}{1.08}
\begin{tabular}{@{}l*{4}{r@{\hspace{1.5pt}}l}@{}}
\toprule
 & \multicolumn{8}{c}{\textbf{Suite}} \\
\cmidrule(lr){2-9}
\textbf{Method} & \multicolumn{2}{c}{Spatial} & \multicolumn{2}{c}{Object} & \multicolumn{2}{c}{Goal} & \multicolumn{2}{c}{Long} \\
\midrule
$\pi_0$ baseline & \suiteresult{\underline{95.93}}{1.29} & \suiteresult{\underline{97.13}}{1.01} & \suiteresult{\underline{92.80}}{1.80} & \suiteresult{80.27}{1.40} \\
$\pi_0$ + AAC ($N=20$) & \suiteresult{90.87}{1.70} & \suiteresult{96.67}{0.50} & \suiteresult{91.33}{1.29} & \suiteresult{\underline{81.73}}{0.83} \\
$\pi_0$ + AutoHorizon & \suiteresult{81.60}{1.64} & \suiteresult{89.33}{1.72} & \suiteresult{87.47}{2.12} & \suiteresult{74.20}{0.87} \\
$\pi_0$ + Ours & \suiteresult{\textbf{96.87}}{1.14} & \suiteresult{\textbf{97.67}}{0.95} & \suiteresult{\textbf{94.93}}{1.17} & \suiteresult{\textbf{82.07}}{1.47} \\
\midrule
$\pi_{0.5}$ baseline & \suiteresult{98.67}{0.31} & \suiteresult{98.07}{0.70} & \suiteresult{96.47}{0.12} & \suiteresult{92.93}{0.92} \\
$\pi_{0.5}$ + AAC ($N=20$) & \suiteresult{98.13}{0.50} & \suiteresult{98.93}{0.31} & \suiteresult{\underline{97.73}}{0.42} & \suiteresult{\underline{94.53}}{0.42} \\
$\pi_{0.5}$ + AutoHorizon & \suiteresult{\underline{98.77}}{0.21} & \suiteresult{\underline{99.17}}{0.25} & \suiteresult{97.20}{0.26} & \suiteresult{91.17}{0.76} \\
$\pi_{0.5}$ + Ours & \suiteresult{\textbf{99.33}}{0.23} & \suiteresult{\textbf{99.33}}{0.23} & \suiteresult{\textbf{98.00}}{0.69} & \suiteresult{\textbf{95.07}}{2.01} \\
\midrule
GR00T N1.5 baseline & \suiteresult{92.40}{3.02} & \suiteresult{98.00}{0.40} & \suiteresult{95.87}{1.40} & \suiteresult{91.87}{0.46} \\
GR00T N1.5 + AAC & \suiteresult{\underline{93.47}}{1.29} & \suiteresult{97.47}{0.23} & \suiteresult{94.00}{1.60} & \suiteresult{\underline{92.00}}{2.23} \\
GR00T N1.5 + AutoHorizon & \suiteresult{92.53}{0.92} & \suiteresult{\underline{98.40}}{0.40} & \suiteresult{\underline{96.53}}{0.61} & \suiteresult{89.47}{3.35} \\
GR00T N1.5 + Ours & \suiteresult{\textbf{93.60}}{0.00} & \suiteresult{\textbf{98.67}}{0.61} & \suiteresult{\textbf{96.80}}{0.80} & \suiteresult{\textbf{93.07}}{2.27} \\
\bottomrule
\end{tabular}
\end{table*}

%% file: tables/3_real_world_results.tex
\begin{table}[t]
\centering
\caption{\textbf{Real-world success rates on SO-101.} We compare KPE-AC with three fixed horizons and AutoHorizon using the same policy within each task. Each method uses 20 trials per Pick-and-Place object and 24 ID / 12 OOD Target Placement trials. ID/OOD denote training/held-out initial object positions. Averages pool all trials within each task. \textbf{Bold} marks the best result per column.}
\label{tab:realworld-results}
\small
\setlength{\tabcolsep}{4pt}
\begin{tabular}{@{}lccccccc@{}}
\toprule
& \multicolumn{7}{c}{Success Rate (\%) $\uparrow$} \\
\cmidrule(lr){2-8}
& \multicolumn{4}{c}{Pick-and-Place} & \multicolumn{3}{c}{Target Placement} \\
\cmidrule(lr){2-5}\cmidrule(lr){6-8}
Method & Banana & Box & Beans & Average & ID & OOD & Average \\
\midrule
$\pi_{0.5}$ ($h=10$) & 35.00 & 25.00 & 35.00 & 31.67 & 33.33 & 25.00 & 30.56 \\
$\pi_{0.5}$ ($h=30$) & 50.00 & 40.00 & 25.00 & 38.33 & 45.83 & 33.33 & 41.67 \\
$\pi_{0.5}$ ($h=50$) & 40.00 & 55.00 & 35.00 & 43.33 & 62.50 & 25.00 & 50.00 \\
\midrule
AutoHorizon & 30.00 & 10.00 & 30.00 & 23.33 & 29.17 & 25.00 & 27.78 \\
KPE-AC (ours) & \textbf{55.00} & \textbf{70.00} & \textbf{40.00} & \textbf{55.00} & \textbf{70.83} & \textbf{50.00} & \textbf{63.89} \\
\bottomrule
\end{tabular}
\end{table}

%% file: tables/4_component_ablation.tex
\begin{table}[t]
\centering
\caption{\textbf{Ablation of KPE and CCC on RoboCasa.} Success rates (\%) are mean $\pm$ SD across three environment seeds. $\checkmark$/$\times$ denote enabled/disabled components. Gain is the difference in mean overall success from fixed $h=5$, in percentage points. \textbf{Bold} marks the highest mean per column, including ties.}
\label{tab:robocasa-component-ablation}
\small
\setlength{\tabcolsep}{3.5pt}
\begin{tabular}{@{}ccrrrrrr@{}}
\toprule
\multicolumn{2}{c}{Components} & \multicolumn{5}{c}{Success Rate (\%)} & \\
\cmidrule(lr){1-2}\cmidrule(lr){3-7}
KPE & CCC & Relocation & Container & Rotation & Button & Overall & Gain \\
\midrule
$\times$ & $\times$ & \robocasaresult{54.10}{0.87} & \robocasaresult{46.48}{0.72} & \robocasaresult{40.38}{5.67} & \robocasaresult{22.38}{2.14} & \robocasaresult{40.83}{1.16} & -- \\
\midrule
$\checkmark$ & $\times$ & \robocasaresult{56.86}{2.97} & \robocasaresult{57.71}{1.87} & \robocasaresult{43.52}{0.44} & \robocasaresult{\textbf{30.67}}{3.34} & \robocasaresult{47.19}{0.69} & +6.36 \\
$\times$ & $\checkmark$ & \robocasaresult{56.29}{3.75} & \robocasaresult{57.33}{2.01} & \robocasaresult{41.14}{1.51} & \robocasaresult{27.33}{0.44} & \robocasaresult{45.52}{1.58} & +4.69 \\
$\checkmark$ & $\checkmark$ & \robocasaresult{\textbf{61.52}}{2.92} & \robocasaresult{\textbf{61.33}}{0.66} & \robocasaresult{\textbf{44.95}}{2.46} & \robocasaresult{\textbf{30.67}}{4.36} & \robocasaresult{\textbf{49.62}}{1.20} & \textbf{+8.79} \\
\bottomrule
\end{tabular}
\end{table}

%% file: sections/05_conclusion.tex
\section{Conclusion}
We introduced KPE-AC, which brings Kinetic Path Energy to action generation for adaptive execution in flow-based VLA models. Our Gaussian analysis motivates correction energy as a relative uncertainty signal, while execution ablations and qualitative rollouts support its usefulness for horizon selection. KPE-AC combines late-correction energy with cross-chunk consistency to adapt the execution horizon without additional action samples or policy training. Experiments across multiple VLA backbones and real-world tasks show improved success over the evaluated adaptive baselines, with lower inference demand than multi-sample AAC on RoboCasa. The gain over the strongest tested fixed horizon on RoboCasa is modest, but is achieved without a separate search for the execution length. KPE-AC requires intermediate flow velocities and, like other open-loop chunking methods, cannot respond to unforeseen scene changes before the next policy query. Extending the approach to other generators and enabling feedback during chunk execution are directions for future work.

\subsection*{AI use statement}
We used generative AI tools to assist with literature search, manuscript drafting and editing, and result analysis and visualization. The authors take responsibility for the final content and claims.

\clearpage

%% file: sections/11_kpe_uncertainty_proof.tex
\section{Correction Energy and Conditional Action Uncertainty}
\label{sec:kpe-uncertainty-proof}

Section~\ref{sec:kpe_vla} uses changes within one generation as a signal of variation across possible actions. We make this connection explicit in a conditional Gaussian setting, where the mean action and its uncertainty can be varied separately. The derivation shows why subtracting the mean velocity removes the former while retaining a dependence on the latter.

\paragraph{Assumptions.}
Fix the observation $o$. Assume a scalar action $A\mid o\sim\mathcal{N}(\mu,\sigma^2)$ with $\mu\in\mathbb{R}$ and $\sigma>0$, and draw $Z\sim\mathcal{N}(0,1)$ independently of $A$ given $o$. For the training interpolation $\widetilde{X}_{\tau}=(1-\tau)Z+\tau A$, use the population-optimal field of the squared-error flow-matching objective,
\begin{equation}
    v^{\star}(x,\tau)
    =\mathbb{E}[A-Z\mid\widetilde{X}_{\tau}=x,o].
    \label{eq:gaussian-kpe-optimal-field}
\end{equation}
Let $x_{\tau}$ be the exact solution of $\dot{x}_{\tau}=v^{\star}(x_{\tau},\tau)$ initialized at a fresh noise sample $x_0=\xi\sim\mathcal{N}(0,1)$. Along this inference trajectory, write $v_{\tau}=v^{\star}(x_{\tau},\tau)$ and $\bar{v}=\int_0^1v_{\tau}\,\mathrm{d}\tau$. The full-trajectory correction energy is
\begin{equation}
    E^{\mathrm{corr}}(\xi)
    =\frac12\int_0^1(v_{\tau}-\bar{v})^2\,\mathrm{d}\tau.
    \label{eq:gaussian-kpe-energy-definition}
\end{equation}
All expectations below are conditional on the fixed observation; we suppress $o$ where unambiguous.

\begin{theorem}[Correction energy and action uncertainty]
\label{thm:kpe-uncertainty}
Under the assumptions above, the expected correction energy is independent of the mean action $\mu$ and proportional to its conditional standard deviation $\sigma$:
\begin{equation}
    \mathbb{E}_{\xi}\left[E^{\mathrm{corr}}(\xi)\mid o\right]
    =\left(1-\frac{\pi}{4}\right)\sigma.
    \label{eq:gaussian-kpe-expectation}
\end{equation}
More precisely, each initial value $\xi\in\mathbb{R}$ gives $E^{\mathrm{corr}}(\xi)=(1-\pi/4)\sigma\xi^2$.
\end{theorem}

The proof separates the generation path into its mean and scale. Lemma~\ref{lem:gaussian-kpe-trajectory} gives this path under the optimal velocity field. Lemma~\ref{lem:gaussian-kpe-integral} then measures how its scale changes relative to a constant-velocity reference, yielding the correction energy.

\begin{lemma}[Gaussian generation trajectory]
\label{lem:gaussian-kpe-trajectory}
Let $r(\tau)=\sqrt{(1-\tau)^2+\sigma^2\tau^2}$. Under the assumptions above, the optimal velocity field is
\begin{equation}
    v^{\star}(x,\tau)
    =\mu+
    \frac{\tau\sigma^2-(1-\tau)}{r(\tau)^2}
    (x-\tau\mu),
    \label{eq:gaussian-kpe-field}
\end{equation}
and its inference trajectory satisfies
\begin{equation}
    x_{\tau}=\tau\mu+r(\tau)\xi,
    \qquad 0\leq\tau\leq1.
    \label{eq:gaussian-kpe-trajectory}
\end{equation}
\end{lemma}

\begin{proof}
The variables $A-Z$ and $\widetilde{X}_{\tau}$ are jointly Gaussian, with
\begin{equation*}
    \begin{aligned}
        \mathbb{E}[A-Z]&=\mu,
        &\mathbb{E}[\widetilde{X}_{\tau}]&=\tau\mu,\\
        \operatorname{Var}(\widetilde{X}_{\tau})&=r(\tau)^2,
        &\operatorname{Cov}(A-Z,\widetilde{X}_{\tau})&=\tau\sigma^2-(1-\tau).
    \end{aligned}
\end{equation*}
The Gaussian conditional-mean formula therefore gives Eq.~(\ref{eq:gaussian-kpe-field}). Since $\sigma>0$, $r(\tau)$ is positive throughout $[0,1]$, and
\begin{equation*}
    \frac{r'(\tau)}{r(\tau)}
    =\frac{\tau\sigma^2-(1-\tau)}{r(\tau)^2}.
\end{equation*}
Setting $y_{\tau}=x_{\tau}-\tau\mu$ reduces the inference ODE to $\dot{y}_{\tau}=[r'(\tau)/r(\tau)]y_{\tau}$. Thus $y_{\tau}/r(\tau)$ is constant. The initial conditions $r(0)=1$ and $y_0=\xi$ give $y_{\tau}=r(\tau)\xi$, proving Eq.~(\ref{eq:gaussian-kpe-trajectory}).
\end{proof}

In particular, $x_1=\mu+\sigma\xi$ has the required action distribution. The energy is evaluated along this inference trajectory, which differs from the straight interpolation of an individual training pair.

\begin{lemma}[Integrated variation of the Gaussian scale]
\label{lem:gaussian-kpe-integral}
For $r(\tau)=\sqrt{(1-\tau)^2+\sigma^2\tau^2}$ with $\sigma>0$,
\begin{equation}
    \int_0^1\left[r'(\tau)-(\sigma-1)\right]^2\,\mathrm{d}\tau
    =\left(2-\frac{\pi}{2}\right)\sigma.
    \label{eq:gaussian-kpe-scale-integral}
\end{equation}
\end{lemma}

\begin{proof}
The endpoints $r(0)=1$ and $r(1)=\sigma$ imply $\int_0^1r'(\tau)\,\mathrm{d}\tau=\sigma-1$. Expanding the square therefore gives
\begin{equation*}
    \int_0^1\left[r'(\tau)-(\sigma-1)\right]^2\,\mathrm{d}\tau
    =\int_0^1r'(\tau)^2\,\mathrm{d}\tau-(\sigma-1)^2.
\end{equation*}
Write $q(\tau)=r(\tau)^2$. Direct differentiation and simplification yield
\begin{equation*}
    r'(\tau)^2
    =\frac{\left[(1+\sigma^2)\tau-1\right]^2}{q(\tau)}
    =1+\sigma^2-\frac{\sigma^2}{q(\tau)}.
\end{equation*}
With $u=[(1+\sigma^2)\tau-1]/\sigma$, the remaining integral is
\begin{equation*}
    \int_0^1\frac{\mathrm{d}\tau}{q(\tau)}
    =\frac{1}{\sigma}\int_{-1/\sigma}^{\sigma}\frac{\mathrm{d}u}{1+u^2}
    =\frac{\arctan\sigma+\arctan(1/\sigma)}{\sigma}
    =\frac{\pi}{2\sigma}.
\end{equation*}
Hence $\int_0^1r'(\tau)^2\,\mathrm{d}\tau=1+\sigma^2-\pi\sigma/2$. Subtracting $(\sigma-1)^2$ gives Eq.~(\ref{eq:gaussian-kpe-scale-integral}).
\end{proof}

\begin{proof}[Proof of Theorem~\ref{thm:kpe-uncertainty}]
By Lemma~\ref{lem:gaussian-kpe-trajectory}, the velocity along the inference path and its mean are
\begin{equation*}
    v_{\tau}=\mu+r'(\tau)\xi,
    \qquad
    \bar{v}=x_1-x_0=\mu+(\sigma-1)\xi.
\end{equation*}
Their difference is $v_{\tau}-\bar{v}=[r'(\tau)-(\sigma-1)]\xi$, so the mean action $\mu$ cancels from every trajectory. Substituting into the energy definition and applying Lemma~\ref{lem:gaussian-kpe-integral} gives
\begin{equation*}
    \begin{aligned}
        E^{\mathrm{corr}}(\xi)
        &=\frac{\xi^2}{2}\int_0^1\left[r'(\tau)-(\sigma-1)\right]^2\,\mathrm{d}\tau\\
        &=\left(1-\frac{\pi}{4}\right)\sigma\xi^2.
    \end{aligned}
\end{equation*}
Taking the expectation over $\xi\sim\mathcal{N}(0,1)$ and using $\mathbb{E}[\xi^2]=1$ proves Eq.~(\ref{eq:gaussian-kpe-expectation}).
\end{proof}

\paragraph{Relation to Action Uncertainty.}
The cancellation of $\mu$ is central to the result: shifting the mean action leaves the expected correction energy unchanged, while increasing its conditional action standard deviation increases that energy linearly. Individual generations still depend on the initial noise through $\xi^2$, so the proportionality concerns their expectation. Under the stated Gaussian and optimal-field assumptions, this establishes a link between full-path correction energy and action uncertainty. Appendix~\ref{sec:kpe-uncertainty-empirical} tests whether the late-correction signal used by our method retains a positive association with uncertainty in a trained policy.

%% file: sections/07_algorithm.tex
\section{Inference Procedure}
\label{sec:inference-procedure}

Algorithm~\ref{alg:kpe-all-overlap} combines the two views of execution developed in Sections~\ref{sec:kpe_chunking} and~\ref{sec:ccc}. At each query, KPE examines the denoising path of one newly generated chunk and proposes a candidate prefix. CCC then compares this plan with the unexecuted part of the previous chunk, aligning actions that refer to the same future time steps. Greater disagreement shortens the candidate and brings the next observation forward. The predicted actions themselves are unchanged. KPE-AC retains only the previous chunk and its executed length between queries. At the first query of an episode, or when no unexecuted overlap remains, it sets $P_t=0$ and uses the KPE candidate directly. Clearing this state at each episode boundary keeps the comparison within a single rollout. Thus, both execution signals are obtained from the current generation and the stored plan, without additional policy calls.

\begin{algorithm}[!htbp]
\caption{KPE-guided action chunking}
\label{alg:kpe-all-overlap}
\begin{algorithmic}[1]
\REQUIRE Current policy inputs; execution bounds $h_{\min}<H$
\REQUIRE Previous chunk $\mathbf{A}_{t-1}$ and executed length $h_{t-1}$, if available
\ENSURE Executed action prefix and updated state for the next query
\STATE Generate one chunk $\mathbf{A}_t$ using Eq.~(\ref{eq:flow_sampling}); retain solver velocities
\STATE Compute late-correction energies using Eq.~(\ref{eq:action_late_kpe})
\STATE Set threshold $\gamma_t$ using Eq.~(\ref{eq:kpe_adaptive_threshold})
\STATE Select candidate $h_t^{\mathrm{KPE}}$ using Eq.~(\ref{eq:kpe-candidate-horizon})
\STATE Initialize $P_t\leftarrow 0$
\IF{a previous chunk has unexecuted actions}
    \STATE Set overlap length $L_t\leftarrow H-h_{t-1}$
    \STATE Align $\mathbf{A}_{t-1}[h_{t-1}:H]$ with $\mathbf{A}_t[0:L_t]$
    \STATE Compute the CCC discrepancy score $P_t$ using Eq.~(\ref{eq:ccc_score})
\ENDIF
\STATE Set $h_t\leftarrow\operatorname{round}\!\left[h_{\min}+(1-P_t)(h_t^{\mathrm{KPE}}-h_{\min})\right]$
\STATE Execute the first $h_t$ actions of $\mathbf{A}_t$
\STATE Store $\mathbf{A}_t$ and $h_t$ for the next query
\end{algorithmic}
\end{algorithm}

%% file: sections/06_experiment_appendix.tex
\section{Simulation Experiments on RoboCasa}
\label{sec:evaluation-protocols}

The RoboCasa experiments examine how execution decisions affect a fixed policy. We first describe the shared evaluation conditions, then examine the computational cost of the resulting execution strategies. Rollout measurements account for policy-query frequency, while per-query timings isolate the overhead of selecting a horizon. We also report the distribution of selected horizons across policy queries.

\subsection{Evaluation Protocol}
\label{sec:robocasa-evaluation}

Our main evaluation uses $\pi_{0.5}$ as the base policy on 28 RoboCasa tasks~\citep{robocasa2024,pi052025}, divided into four groups of seven: Relocation, Container, Rotation, and Button. All methods share the checkpoint and are evaluated for 50 episodes per task and seed across three environment seeds, giving 4,200 episodes per method. We compare KPE-AC with the $\pi_{0.5}$ baselines at execution horizons $h\in\{5,10,30,50\}$, AAC with 20 sampled chunks per query~\citep{aac2026}, and AutoHorizon~\citep{autohorizon2026}. Each fixed-horizon baseline executes the first $h$ actions of every generated chunk before querying the policy again.

To distinguish the benefit of responding to the current predictions from the benefit of a particular horizon distribution, we include a matched random-horizon control. It independently samples a horizon at each query from a fixed histogram of KPE-AC's selections pooled over successful and failed rollouts. The checkpoint and evaluation conditions are unchanged, but the selected horizon does not depend on the current observation, KPE energy, or CCC signal.

\paragraph{AutoHorizon.}
We adapt the released AutoHorizon method to our JAX-based RoboCasa policy, using the same checkpoint and ten-step generation process as the other methods. We extract action-token self-attention at the third denoising step, average over layers and heads, and apply the released bidirectional selector with entropy quantile $0.9$, hold threshold $0.3$, and execution bounds $[1,50]$. Each query generates one chunk. Table~\ref{tab:robocasa-success-n50} reports the three-seed success comparison, while Figure~\ref{fig:robocasa-horizon-efficiency} retains the 1,400-episode compute and horizon-distribution analysis with the same policy and selector settings.

\paragraph{Metrics.}
We report task success together with policy queries, generated chunks, actual execution lengths, policy time, and estimated FLOPs. Queries and generated chunks measure different aspects of inference demand: each AAC query produces 20 candidates, whereas AutoHorizon and KPE-AC produce one. Actual execution lengths also account for chunks truncated when an episode ends. We normalize rollout costs by the total executed environment steps across successful and failed episodes, placing runs of different lengths on the same per-step basis.

\input{sections/08_inference_compute}

\subsection{Selected-Horizon Distributions}
\label{sec:selected-horizon-protocol}
\begin{figure}[!htbp]
    \centering
    \includegraphics[width=\textwidth]{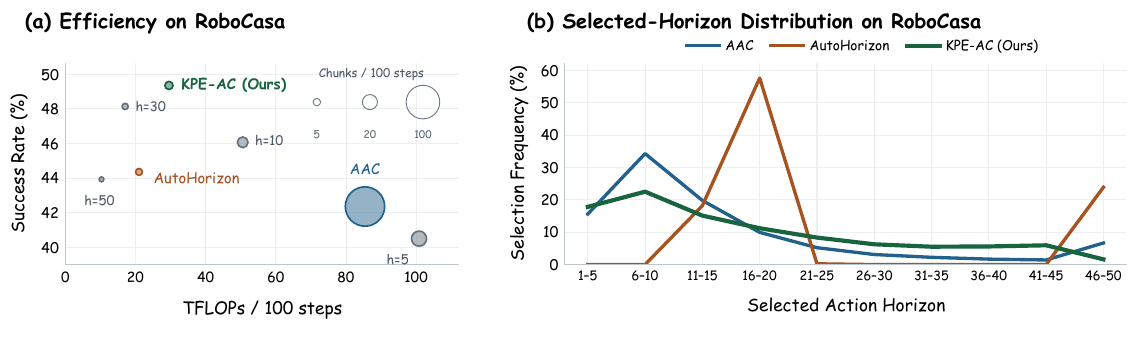}
    \caption{\textbf{RoboCasa efficiency and horizon selection.} (a) Success versus estimated TFLOPs; circle area represents generated chunks. Costs are per 100 executed steps. (b) Query-weighted horizon frequencies in five-action bins. Both panels use the 1,400-episode analysis; Table~\ref{tab:robocasa-success-n50} reports success over three environment seeds.}
    \label{fig:robocasa-horizon-efficiency}
\end{figure}

Figure~\ref{fig:robocasa-horizon-efficiency} connects task success to the amount and timing of policy inference. Figure~\ref{fig:robocasa-horizon-efficiency}(a) places each method by its success rate and estimated compute, with circle area indicating generated chunks. The separation between KPE-AC and AAC shows the benefit of using an existing generation path as an execution signal: KPE-AC achieves higher success while avoiding repeated candidate generation. AutoHorizon makes a different trade-off, using fewer policy queries at lower task success. The fixed-horizon results also show that more frequent inference does not necessarily improve success. KPE-AC achieves higher success than $h=5$ and $h=10$ with lower compute, supporting the value of adapting when to request new observations. Together with the comparison to AAC, these results show that useful execution guidance can be obtained from the existing generation process without additional action samples.

Figure~\ref{fig:robocasa-horizon-efficiency}(b) summarizes one selected horizon per policy query over all 1,400 episodes. We use five-action bins and normalize by each method's total query count, so each curve sums to 100\%. Each AAC query contributes one selection despite generating 20 candidates; KPE-AC contributes the horizon after CCC adjustment. The allowed ranges are 2--50 for AAC, 1--50 for AutoHorizon, and 5--50 for KPE-AC. Horizons are recorded before truncation at episode termination. Thus, the curves describe query-weighted policy decisions across the evaluated tasks.

AAC tends to select shorter horizons, while AutoHorizon concentrates its selections around 16--20 actions and the maximum horizon. KPE-AC distributes its selections across a wider range of intermediate horizons, allowing it to execute longer prefixes while still requesting a new observation before the full chunk ends. Its higher success is therefore achieved without consistently reducing execution to the shortest possible prefix. Together with Figure~\ref{fig:robocasa-horizon-efficiency}(a), this behavior shows that KPE-AC can retain longer action sequences while keeping inference costs below those of frequent replanning. This distribution complements its task success by showing that each method uses both frequent feedback and longer execution prefixes across the benchmark. Appendix~\ref{sec:additional-qualitative-results} shows how the selected horizon changes over individual rollouts.

\FloatBarrier

%% file: sections/08_inference_compute.tex
\subsection{Inference Cost and Runtime}
\label{sec:inference-compute}

\paragraph{Inference Cost.}
An execution strategy can reduce the cost of a query yet require more queries during a task. We therefore examine both per-query computation and rollout-level inference demand. The FLOP estimate describes the arithmetic cost of image processing, action generation, and horizon selection. We relate this cost to the number of queries and generated chunks per executed environment step, then report policy time and the overhead of KPE and CCC. This separates the cost of choosing an execution horizon from the cost of following the resulting schedule.

The FLOP estimate includes image encoding, vision--language prefix processing, all denoising steps, and method-specific horizon selection. We count matrix products, convolutions, and elementwise arithmetic, including normalization and softmax, from the traced JAX graph and selector implementation. A multiply--add counts as two FLOPs; elementary functions count as one logical operation, except reciprocal square roots, which count as two. Dense padding is included. Common pre/post-processing, random-number generation, integer operations, comparisons, logging, communication, and simulator I/O are excluded. This defines an arithmetic-cost comparison independent of wall-clock execution and communication overhead.

\paragraph{Computational Cost per Policy Query.}
The RoboCasa policy processes three $224\times224$ images and a state-conditioned prompt padded to 200 tokens, giving a 968-token prefix. It generates a $50\times32$ action chunk with ten denoising steps. All 32 model action dimensions are counted, including the dimensions not executed by the robot. Let $F_{\mathrm{pre}}$ denote image encoding and prefix processing, $F_{\mathrm{den}}$ the cost of generating one candidate through all denoising steps, and $C_{m,e,q}$ the additional arithmetic for method $m$ at query $q$ of episode $e$. Then
\begin{equation}
    F_{m,e,q}=F_{\mathrm{pre}}+N_mF_{\mathrm{den}}+C_{m,e,q},
    \label{eq:query-flops}
\end{equation}
where $N_m=20$ for AAC and $N_m=1$ for the other evaluated methods. The decomposition separates visual-language processing, which occurs once per query, from action generation, which scales with the number of candidates. AAC shares the prefix pass across its batch of candidates, so generating 20 chunks does not multiply the entire policy cost by 20. The resulting backbone costs are 5.0310 TFLOPs for one candidate and 12.4372 TFLOPs for AAC, before adding selector arithmetic.

The term $C_{m,e,q}$ accounts for correction-energy and cross-chunk calculations in KPE-AC, attention extraction and horizon selection in AutoHorizon, and entropy and cumulative-motion calculations in AAC. For AutoHorizon, this includes the additional query--key product, full-key softmax, layer/head reduction, and bidirectional selector used by our implementation. Recorded overlap lengths determine KPE-AC's query-dependent costs. For AAC and AutoHorizon selector arithmetic, lower and upper bounds yield the same reported TFLOPs to two decimal places.

\paragraph{Summation.}
Let $Q_{m,e}$ and $S_{m,e}$ denote the number of policy queries and executed environment steps in episode $e$. We normalize total cost by total executed steps:
\begin{equation}
    \begin{aligned}
        \mathrm{TFLOPs}/100
        &=\frac{100\sum_e\sum_{q=1}^{Q_{m,e}}F_{m,e,q}}
        {10^{12}\sum_e S_{m,e}},\\
        \mathrm{Chunks}/100
        &=\frac{100N_m\sum_e Q_{m,e}}{\sum_e S_{m,e}}.
    \end{aligned}
    \label{eq:rollout-normalized-cost}
\end{equation}
For the FLOP analysis in Figure~\ref{fig:robocasa-horizon-efficiency}(a), both metrics pool the 1,400-episode evaluation, including failures, and count every generated candidate. Dividing the total cost by the total executed steps gives equal weight to each environment step. A final chunk is counted even when the episode ends before it is fully executed, which explains small differences between the measured chunk count for a fixed horizon $h$ and $100/h$. We aggregate unrounded costs and round only the reported results. These quantities determine the horizontal positions and circle areas in Figure~\ref{fig:robocasa-horizon-efficiency}(a).

\paragraph{Rollout-Level Efficiency.}
The same rollout normalization allows us to compare query counts and policy time alongside success (Table~\ref{tab:rollout-efficiency}). Mean actual horizon is the number of executed actions per policy query, including truncation at episode termination. It connects query frequency to the amount of motion completed between observations, while the generated-chunk count also captures the additional candidates sampled by AAC.

KPE-AC achieves higher success than AAC while reducing generated chunks per 100 steps from 137.78 to 5.87 and policy time from 86.47 to 16.03 ms per environment step. AutoHorizon provides a different comparison: KPE-AC executes shorter prefixes on average (17.04 vs 24.03 actions), accepting more frequent queries in return for higher success. The matched random control makes almost the same number of queries as KPE-AC but achieves lower success. Thus, both the cost of each generation and the choice of when to replan contribute to the observed success--cost trade-off.

\input{tables/robocasa_rollout_efficiency}

\paragraph{Runtime Overhead per Query.}
To separate selector overhead from changes in query frequency, we also compare the base policy with KPE and CCC added under matched timing conditions. Correction KPE reuses velocities already computed during action generation, while CCC compares the current chunk with the stored previous chunk. Neither component requires additional model evaluations, and both add only minimal computation. Table~\ref{tab:runtime-overhead} shows that the base policy takes 134.82 ms per query. Adding KPE increases this to 136.02 ms, and adding CCC further increases it to 136.12 ms. Thus, KPE adds 1.20 ms and CCC adds only another 0.10 ms. The full method introduces just 1.30 ms of additional time per query, corresponding to approximately 1\% overhead. KPE-AC therefore enables adaptive execution with very little additional cost per policy query.

\input{tables/runtime_overhead}

%% file: tables/robocasa_rollout_efficiency.tex
\begin{table}[t]
\centering
\caption{\textbf{Rollout-level efficiency on RoboCasa.} Policy queries and generated chunks are normalized per 100 executed environment steps. Mean actual horizon counts executed actions per query, including episode truncation. Policy time is reported per environment step. Successful and failed episodes are included.}
\label{tab:rollout-efficiency}
\small
\setlength{\tabcolsep}{3pt}
\renewcommand{\arraystretch}{1.08}
\begin{tabular}{@{}lrrrrr@{}}
\toprule
Method & Success (\%) & Queries /100 steps & Chunks /100 steps & \shortstack{Mean actual\\horizon} & \shortstack{Policy ms /\\env. step} \\
\midrule
Fixed $h=5$ & 40.83 & 20.04 & 20.04 & 4.99 & 127.51 \\
Fixed $h=10$ & 47.14 & 10.05 & 10.05 & 9.95 & 67.04 \\
Fixed $h=30$ & 48.68 & 3.39 & 3.39 & 29.50 & 24.50 \\
Fixed $h=50$ & 43.90 & 2.05 & 2.05 & 48.80 & 13.48 \\
\midrule
AAC ($N=20$) & 42.21 & 6.89 & 137.78 & 14.52 & 86.47 \\
AutoHorizon & 45.90 & 4.16 & 4.16 & 24.03 & 27.53 \\
Matched random horizon & 46.94 & 5.88 & 5.88 & 17.00 & 16.12 \\
KPE-AC & 49.62 & 5.87 & 5.87 & 17.04 & 16.03 \\
\bottomrule
\end{tabular}
\end{table}

%% file: tables/runtime_overhead.tex
\begin{table}[t]
\centering
\caption{\textbf{Runtime overhead per query.} Steady-state latency with matched inputs, hardware, precision, and denoising steps. Overhead is relative to the base policy's mean latency.}
\label{tab:runtime-overhead}
\small
\setlength{\tabcolsep}{3pt}
\renewcommand{\arraystretch}{1.08}
\begin{tabular}{@{}lrrrrr@{}}
\toprule
Variant & Mean ms/query & Median & P95 & Added ms & Overhead (\%) \\
\midrule
Base policy & 134.82 & 134.74 & 136.11 & 0.00 & 0.00 \\
Base + KPE & 136.02 & 136.00 & 137.48 & 1.20 & 0.89 \\
Base + KPE + CCC & 136.12 & 136.11 & 137.61 & 1.30 & 0.97 \\
\bottomrule
\end{tabular}
\end{table}

%% file: sections/12_libero_appendix.tex
\section{Transfer Across Flow-Based VLAs}
\label{sec:libero-appendix}

The LIBERO experiments examine whether the same execution rule remains useful across policy architectures and action chunk lengths. We compare adaptive methods under shared evaluation conditions and then vary the fixed horizon to assess performance beyond the default execution lengths. A separate comparison with published results places these controlled experiments in the broader benchmark context.

\subsection{Evaluation Protocol}
\label{sec:libero-evaluation}

We evaluate the baseline, AAC~\citep{aac2026}, AutoHorizon~\citep{autohorizon2026}, and KPE-AC on LIBERO's Spatial, Object, Goal, and Long suites, each with ten tasks~\citep{libero2023}. Every method uses three environment seeds (7, 17, and 27), with 50 episodes per task and seed, totaling 6,000 episodes per method and backbone. Table~\ref{tab:libero-backbone-transfer} reports the mean and sample standard deviation of each suite's success rate across seeds. The $\pi_0$ and $\pi_{0.5}$ policies generate chunks of 50 and 10 actions, respectively. Their default fixed-horizon baselines execute five actions per query. GR00T N1.5 generates and, in its baseline, executes 16 actions per query. We use the released OpenPI LIBERO checkpoints for $\pi_0$ and $\pi_{0.5}$~\citep{pi02024,pi052025,openpilibero2025}, and a publicly available GR00T N1.5 checkpoint jointly fine-tuned on all four LIBERO suites\footnote{\fontsize{8}{9}\selectfont\url{https://huggingface.co/ryanhoangt/gr00t-n1.5-libero-joint-4-subsets-ckpt-60k}}. Within each backbone, all methods share the checkpoint, observation preprocessing, action-generation settings, and task termination conditions; only the execution strategy changes. No policy weights are updated for horizon selection.

\paragraph{Adaptive-baseline Configuration.}
We use the publicly released horizon-selection procedures and settings for AAC and AutoHorizon. AAC uses $N=20$ candidate chunks per query and a motion threshold of $3.0$. AutoHorizon extracts action self-attention at the third denoising step and uses an entropy quantile of $0.9$ and a hold threshold of $0.3$. These settings remain fixed across backbones. All three adaptive methods share the bounds $[2,H]$, with $H=50$, $10$, and $16$ for $\pi_0$, $\pi_{0.5}$, and GR00T N1.5, respectively; thus GR00T uses $h_{\min}=2$. KPE-AC uses late-five-step correction energy, a threshold computed from each chunk's mean and maximum energies, and the same CCC rule across backbones. Matching the execution bounds gives the methods a common range while retaining their respective selection procedures.

\subsection{Fixed-Horizon Comparisons}
\label{sec:libero-fixed-horizons}

The default horizons provide a common baseline, but a different fixed length may suit a particular backbone or suite better. We therefore evaluate $h\in\{5,10,25,50\}$ for $\pi_0$, $h\in\{5,10\}$ for $\pi_{0.5}$, and $h\in\{4,8,16\}$ for GR00T N1.5, retaining the evaluation protocol in Section~\ref{sec:libero-evaluation}. Only the number of actions executed before the next query changes. Table~\ref{tab:libero-fixed} reports suite-wise success and the overall mean, which equally weights the four suites.

For $\pi_0$, $h=10$ gives the highest fixed-horizon overall success, whereas $h=25$ performs best on Long. KPE-AC remains close to the best fixed result overall and achieves the highest means on Spatial and Goal. On $\pi_{0.5}$ and GR00T, it achieves the highest mean overall success, while individual suites can still favor a fixed length. Together, these comparisons show that the preferred execution length depends on the backbone and task suite, and that KPE-AC provides competitive performance without selecting a fixed length separately for each setting.

\input{tables/libero_fixed_horizons}

% \clearpage
\subsection{Comparison with Prior Works on LIBERO}
\label{sec:published-libero}

Table~\ref{tab:libero-published-sota} places our $\pi_{0.5}$ result alongside previously reported LIBERO suite scores, retaining the training and evaluation settings of each source. The table notes distinguish the original model references from the sources of the reported results. The CoT-VLA average is recomputed from its four suite scores because the original table reports an inconsistent average; this exception is marked in the table. AAC and AutoHorizon use their reported GR00T N1.5 and $\pi_{0.5}$ backbones, respectively~\citep{aac2026,autohorizon2026}. These results provide broader benchmark context alongside the controlled comparisons in Table~\ref{tab:libero-backbone-transfer}. The published scores summarize complete policy systems with different checkpoints and evaluation protocols. The matched comparisons in Tables~\ref{tab:libero-backbone-transfer} and~\ref{tab:libero-fixed} instead isolate how execution strategy affects a shared policy, providing the basis for assessing the benefit of KPE-AC.

\input{tables/6_libero_published_sota}

%% file: tables/libero_fixed_horizons.tex
\begin{table}[t]
\centering
\caption{\textbf{Fixed-horizon comparisons on LIBERO.} Success rates (\%) are mean $\pm$ sample SD across the same three environment seeds. Overall equally weights the four suites. All variants share the checkpoint and evaluation settings within each backbone. Bold and underlined means mark the best and second-best results within each backbone and column, including ties.}
\label{tab:libero-fixed}
\small
\setlength{\tabcolsep}{3pt}
\renewcommand{\arraystretch}{1.08}
\resizebox{\linewidth}{!}{%
\begin{tabular}{@{}llccccc@{}}
\toprule
Backbone & Execution rule & Spatial & Object & Goal & Long & Overall \\
\midrule
$\pi_0$ ($H=50$) & Fixed $h=5$ (default) & $\underline{95.93} \pm 1.29$ & $97.13 \pm 1.01$ & $92.80 \pm 1.80$ & $80.27 \pm 1.40$ & $91.53 \pm 0.26$ \\
 & Fixed $h=10$ & $95.87 \pm 0.61$ & $\mathbf{98.53} \pm 1.62$ & $\underline{94.27} \pm 1.40$ & $\underline{84.93} \pm 0.61$ & $\mathbf{93.40} \pm 0.66$ \\
 & Fixed $h=25$ & $89.47 \pm 2.72$ & $94.93 \pm 1.22$ & $92.27 \pm 2.31$ & $\mathbf{86.93} \pm 0.83$ & $90.90 \pm 0.20$ \\
 & Fixed $h=50$ & $80.40 \pm 0.40$ & $78.80 \pm 0.40$ & $80.80 \pm 2.50$ & $63.73 \pm 1.40$ & $75.93 \pm 0.32$ \\
 & KPE-AC & $\mathbf{96.87} \pm 1.14$ & $\underline{97.67} \pm 0.95$ & $\mathbf{94.93} \pm 1.17$ & $82.07 \pm 1.47$ & $\underline{92.88} \pm 0.31$ \\
\midrule
$\pi_{0.5}$ ($H=10$) & Fixed $h=5$ (default) & $98.67 \pm 0.31$ & $98.07 \pm 0.70$ & $\underline{96.47} \pm 0.12$ & $92.93 \pm 0.92$ & $96.53 \pm 0.45$ \\
 & Fixed $h=10$ & $\underline{98.80} \pm 0.40$ & $\underline{98.53} \pm 0.23$ & $\mathbf{98.00} \pm 0.80$ & $\mathbf{95.60} \pm 0.40$ & $\underline{97.73} \pm 0.21$ \\
 & KPE-AC & $\mathbf{99.33} \pm 0.23$ & $\mathbf{99.33} \pm 0.23$ & $\mathbf{98.00} \pm 0.69$ & $\underline{95.07} \pm 2.01$ & $\mathbf{97.93} \pm 0.71$ \\
\midrule
GR00T ($H=16$) & Fixed $h=16$ (default) & $92.40 \pm 3.02$ & $98.00 \pm 0.40$ & $\underline{95.87} \pm 1.40$ & $\underline{91.87} \pm 0.46$ & $94.53 \pm 0.59$ \\
 & Fixed $h=4$ & $93.47 \pm 0.61$ & $94.67 \pm 1.22$ & $92.93 \pm 1.85$ & $86.53 \pm 1.62$ & $91.90 \pm 0.66$ \\
 & Fixed $h=8$ & $\mathbf{94.00} \pm 1.20$ & $\mathbf{99.33} \pm 0.46$ & $95.73 \pm 0.83$ & $90.00 \pm 2.43$ & $\underline{94.77} \pm 0.76$ \\
 & KPE-AC & $\underline{93.60} \pm 0.00$ & $\underline{98.67} \pm 0.61$ & $\mathbf{96.80} \pm 0.80$ & $\mathbf{93.07} \pm 2.27$ & $\mathbf{95.53} \pm 0.61$ \\
\bottomrule
\end{tabular}
}
\end{table}

%% file: tables/6_libero_published_sota.tex
\begin{table*}[!htbp]
\centering
\caption{\textbf{LIBERO success rates (\%).} Checkpoints and evaluation protocols vary by method. \textbf{Bold} and \underline{underlined} values mark the best and second-best results per column.}
\label{tab:libero-published-sota}
\small
\begin{tabular}{lrrrrr}
\toprule
Method & Spatial & Object & Goal & Long & Average \\
\midrule
\multicolumn{6}{l}{\emph{Representative VLA policies}} \\
LAPA~\citep{lapa2024} & 73.8 & 74.6 & 58.8 & 55.4 & 65.7 \\
CoT-VLA~\citep{cotvla2025} & 87.5 & 91.6 & 87.6 & 69.0 & $83.9^{\dagger}$ \\
WorldVLA~\citep{worldvla2025} & 87.6 & 96.2 & 83.4 & 60.0 & 81.8 \\
$\pi_0$-FAST~\citep{fast2025} & 96.4 & 96.8 & 88.6 & 60.2 & 85.5 \\
VILLA-X~\citep{villax2025} & 97.5 & 97.0 & 91.5 & 74.5 & 90.1 \\
GR00T N1~\citep{grootn12025} & 94.4 & 97.6 & 93.0 & 90.6 & 93.9 \\
$\pi_0$~\citep{pi02024} & 96.8 & 98.8 & 95.8 & 85.2 & 94.2 \\
$\pi_{0.5}$ baseline~\citep{pi052025} & 98.8 & 98.2 & \textbf{98.0} & 92.4 & \underline{96.9} \\
UniVLA~\citep{univla2025} & 96.5 & 96.8 & 95.6 & 92.0 & 95.2 \\
MergeVLA~\citep{mergevla2026} & 98.0 & 98.6 & 95.0 & \underline{95.0} & 96.7 \\
\midrule
\multicolumn{6}{l}{\emph{Adaptive models}} \\
GR00T N1.5 + AAC~\citep{aac2026} & 94.4 & 98.6 & 94.2 & 92.8 & 95.0 \\
$\pi_{0.5}$ + AutoHorizon~\citep{autohorizon2026} & \underline{99.1} & \underline{99.2} & \underline{97.5} & 91.6 & \underline{96.9} \\
\textbf{$\pi_{0.5}$ + KPE-AC (ours)} & \textbf{99.3} & \textbf{99.3} & \textbf{98.0} & \textbf{95.1} & \textbf{97.9} \\
\bottomrule
\end{tabular}
\par\smallskip
\begin{minipage}{0.96\linewidth}
\footnotesize
LAPA results are from UniVLA (Table~I; \citealp{univla2025}); $\pi_0$ and $\pi_0$-FAST results are from OpenVLA-OFT (Table~I; \citealp{openvlaoft2025}); GR00T N1 results are from InstructVLA (Table~10; \citealp{instructvla2025}). The $\pi_{0.5}$ results are from the official OpenPI LIBERO evaluation~\citep{openpilibero2025}, with its reported average of 96.85\% rounded to 96.9\%.
\par
$\dagger$ CoT-VLA's suite scores average to 83.925\%; its original Table~1 reports 81.13\%. We report the recomputed mean.
\end{minipage}
\end{table*}

%% file: sections/14_additional_ablations.tex
\section{Additional Ablation Studies}
\label{sec:additional-ablations}

The component analysis in Section~\ref{sec:ablations} establishes the complementary roles of KPE and CCC. We next examine the design of the energy signal: whether to remove overall transport, which velocity reference to use, whether to normalize by the initial noise, and which denoising steps to include. Each comparison changes one part of the signal while retaining the policy and the remaining execution settings.

The component, raw-versus-corrected energy, and denoising-window comparisons use the main RoboCasa checkpoint and three environment seeds, with 50 episodes per task and seed across 28 tasks (4,200 episodes per variant). Their corrected Late-5 configuration is the full KPE-AC method in Table~\ref{tab:robocasa-success-n50}. Reference and normalization comparisons also cover LIBERO; their RoboCasa runs use 12 tasks, randomly selecting three from each of the four task groups, with 25 episodes per task and seed. All variants, including the KPE-AC control, use the same selected tasks and retain the execution bounds of the main evaluation. All success summaries report means and sample standard deviations across seeds.

\paragraph{CCC-Only Horizon Selection.}
\label{sec:component-ablation-protocol}

For CCC only in Table~\ref{tab:robocasa-component-ablation}, the reference horizon is the full chunk length $H=50$. When consecutive chunks overlap, we compute $P_t$ using Equation~\ref{eq:ccc_score} and execute $h_t=\lfloor 5+45(1-P_t)+\tfrac{1}{2}\rfloor$ actions. This implements nearest-integer rounding with half-integers rounded up. Otherwise, including at the first query and after a fully executed chunk, we execute five actions to establish overlap for the next query. No KPE signal enters this decision.

\subsection{Effect of Correcting KPE}
\label{sec:kpe-correction-ablation}

Raw KPE includes the energy needed to transport noise to the final action, whereas correction KPE measures deviations from the mean velocity along that path. To test the effect of this distinction on execution, we compare raw and corrected late KPE while holding the denoising window, horizon-selection rule, and CCC adjustment fixed. The only change is whether the full-trajectory mean velocity is subtracted before computing energy. Table~\ref{tab:robocasa-kpe-signal-ablation} shows a 2.07-percentage-point improvement in mean overall success with correction, with the largest gains on Relocation and Container. This controlled comparison supports using deviations from overall transport for horizon selection. Together with the component ablation in Table~\ref{tab:robocasa-component-ablation} and the matched-path visualizations in Appendix~\ref{sec:matched-kpe-analysis}, it provides task-level evidence for the execution signal beyond its association with variability across sampled actions.

\input{tables/5_robocasa_kpe_signal_ablation}

\subsection{Choice of Velocity Reference}
\label{sec:velocity-reference-ablation}

The benefit of subtracting mean velocity motivates examining the reference itself. We use the full-path mean because it represents constant-velocity transport from the initial noise to the final action prediction. It allows late corrections to be measured relative to the complete generation trajectory. This distinction matters because the earlier steps form a prediction from noise, while later corrections occur closer to the actions that will be executed, as discussed in Section~\ref{sec:kpe_vla}. The stage-dependent treatment of velocity in the kinetic analysis of image generation~\citep{kpe2026} also motivates interpreting late motion relative to the full trajectory.

We compare the full-path mean with two references drawn only from the end of generation: the mean over the final five denoising steps and the last available solver velocity, termed the late-window mean and terminal references. A projection variant, evaluated on $\pi_0$ and $\pi_{0.5}$, instead projects each step's velocity onto the direction from initial noise to final prediction and measures the orthogonal residual. All variants accumulate energy over the same final five steps and retain the horizon-selection and CCC rules. Tables~\ref{tab:velocity-reference-libero-overall} and~\ref{tab:velocity-reference-robocasa} report the LIBERO and RoboCasa comparisons. As described above, the reduced RoboCasa evaluation has its own full-path-mean control, whose success rate differs from the main 28-task result.

The full-path mean achieves higher mean success than both late-window and terminal references on every LIBERO backbone and on RoboCasa. Projection gives a similar result on $\pi_0$, while full-path mean performs better on $\pi_{0.5}$ and RoboCasa. These results support measuring late corrections against the complete transport, which is the basis for choosing the full-path mean as the reference.

\input{tables/velocity_reference_libero}
\input{tables/velocity_reference_robocasa}

\subsection{Effect of Initial-Noise Normalization}
\label{sec:noise-normalization-ablation}

With the reference fixed to the full-path mean, we examine whether accounting explicitly for initial noise improves execution. In the Gaussian model of Appendix~\ref{sec:kpe-uncertainty-proof}, expected correction energy reflects action uncertainty, but an individual generation also depends on its noise draw. A common change in energy scale already cancels in KPE-AC's adaptive threshold: for any positive factor $c_t$, replacing every energy by $\widetilde E_{t,i}=E_{t,i}/c_t$ gives $\widetilde\gamma_t=\gamma_t/c_t$. Hence, $\widetilde E_{t,i}>\widetilde\gamma_t$ holds exactly when $E_{t,i}>\gamma_t$, leaving the candidate horizon unchanged. The all-zero case is unchanged as well.

Action-specific normalization can still change the relative energy profile. We test it by dividing each position's energy by the squared norm of its initial noise over the active action coordinates and recomputing the threshold from the normalized energies. The original and normalized variants use the same policy and execution settings on LIBERO (Table~\ref{tab:noise-execution}) and the same reduced RoboCasa protocol (Table~\ref{tab:noise-execution-robocasa}). This isolates the effect of changing the relative energies used to select the horizon.

The original energy yields higher mean overall success on each LIBERO backbone and on RoboCasa. Normalization improves GR00T's Spatial result, but this gain does not carry over to its aggregate performance. The execution comparisons therefore support using the original relative correction energies with the adaptive threshold, without an additional per-action noise adjustment.

\input{tables/noise_normalization_libero}
\input{tables/noise_normalization_robocasa}

\subsection{Effect of the Denoising Window}
\label{sec:denoising-window-ablation}

After examining the reference and noise normalization, we keep the original correction energy and vary the interval over which it is accumulated. Table~\ref{tab:robocasa-denoising-window-ablation} compares Late-3, Late-5, Late-7, and Full-10 under the same execution bounds and CCC rule. Every variant retains all ten denoising updates, so the comparison changes the execution signal without changing action generation.

Late-5 achieves the highest mean overall success, with Late-7 and Full-10 within one percentage point. The results support using a late window without suggesting that success depends on a single precise boundary. Our choice of five steps follows the energy pattern in Figure~\ref{fig:kpe_analysis}, where a low-energy region around step 5 separates the early and late concentrations of correction energy. Accumulating the final five steps captures the later corrections as the prediction approaches the actions to be executed.

\paragraph{Denoising Steps.}
Index the ten Euler updates by $k=0,\ldots,9$ in generation order. Under the paper's noise-to-action convention, update $k$ evaluates velocity at $\tau_k=k/10$ and advances to $\tau_{k+1}$. Late-3 uses $k=7,8,9$ and covers $[0.7,1]$; Late-5 uses $k=5,\ldots,9$ and covers $[0.5,1]$; Late-7 uses $k=3,\ldots,9$ and covers $[0.3,1]$; Full-10 uses all ten updates and covers $[0,1]$. The implementation's solver time decreases from $1$ to $0$ and equals $1-\tau$, so the Late-5 velocity evaluations occur at solver times $0.5,0.4,0.3,0.2,0.1$.

\input{tables/robocasa_denoising_window_ablation}

%% file: tables/5_robocasa_kpe_signal_ablation.tex
\begin{table}[t]
\centering
\caption{\textbf{Effect of KPE correction on RoboCasa.} Success rates (\%) are mean $\pm$ sample SD across three seeds, with 50 episodes per task and seed. Both variants use the final five denoising steps; raw KPE omits full-path mean-velocity subtraction. The policy, execution bounds, horizon-selection rule, and CCC adjustment are unchanged. \textbf{Bold} marks the highest mean per column.}
\label{tab:robocasa-kpe-signal-ablation}
\small
\setlength{\tabcolsep}{4pt}
\begin{tabular}{@{}lrrrrr@{}}
\toprule
& \multicolumn{5}{c}{Success Rate (\%)} \\
\cmidrule(lr){2-6}
KPE signal & Relocation & Container & Rotation & Button & Overall \\
\midrule
Raw late KPE & \robocasaresult{56.76}{2.70} & \robocasaresult{57.24}{5.12} & \robocasaresult{44.86}{2.49} & \robocasaresult{\textbf{31.33}}{1.32} & \robocasaresult{47.55}{1.80} \\
Corrected late KPE & \robocasaresult{\textbf{61.52}}{2.92} & \robocasaresult{\textbf{61.33}}{0.66} & \robocasaresult{\textbf{44.95}}{2.46} & \robocasaresult{30.67}{4.36} & \robocasaresult{\textbf{49.62}}{1.20} \\
\bottomrule
\end{tabular}
\end{table}

%% file: tables/velocity_reference_libero.tex
\begin{table}[t]
\centering
\caption{\textbf{Velocity-reference comparison on LIBERO.} Overall success rates (\%) are mean $\pm$ seed SD, equally weighting the four suites. Bold and underlined values mark the highest and second-highest means within each backbone, including ties. Projection is evaluated on $\pi_0$ and $\pi_{0.5}$ only; a dash denotes an unevaluated setting.}
\label{tab:velocity-reference-libero-overall}
\small
\setlength{\tabcolsep}{3pt}
\renewcommand{\arraystretch}{1.08}
\begin{tabular}{@{}lcccc@{}}
\toprule
Benchmark / backbone & Full-path mean (Ours) & Late-window mean & Terminal & Projection \\
\midrule
LIBERO / $\pi_0$ & $\underline{92.88 \pm 0.31}$ & $90.50 \pm 0.53$ & $91.20 \pm 0.75$ & $\boldsymbol{92.92 \pm 0.68}$ \\
LIBERO / $\pi_{0.5}$ & $\boldsymbol{97.93 \pm 0.71}$ & $96.57 \pm 0.50$ & $\underline{96.87 \pm 0.12}$ & $96.67 \pm 0.38$ \\
LIBERO / GR00T & $\boldsymbol{95.53 \pm 0.61}$ & $\underline{93.37 \pm 0.06}$ & $\underline{93.37 \pm 0.71}$ & --- \\
\bottomrule
\end{tabular}
\end{table}

%% file: tables/velocity_reference_robocasa.tex
\begin{table}[t]
\centering
\caption{\textbf{Velocity-reference comparison on RoboCasa with $\pi_{0.5}$.} Success rates (\%) are mean $\pm$ seed SD. All variants, including full-path mean, use the same 12 randomly selected tasks (three per task group), with 25 episodes per task and seed and unchanged execution bounds. This reduced evaluation accounts for the control's difference from the main 28-task result. Queries are normalized per 100 environment steps. Bold and underlined values mark the highest and second-highest mean success rates.}
\label{tab:velocity-reference-robocasa}
\small
\setlength{\tabcolsep}{3pt}
\renewcommand{\arraystretch}{1.08}
\begin{tabular}{@{}lcccc@{}}
\toprule
Metric & Full-path mean (Ours) & Late-window mean & Terminal & Projection \\
\midrule
Success (\%) & $\boldsymbol{48.89 \pm 3.06}$ & $45.28 \pm 1.21$ & $45.83 \pm 1.82$ & $\underline{48.67 \pm 1.42}$ \\
Queries /100 steps & 5.87 & 6.29 & 6.60 & 5.71 \\
\bottomrule
\end{tabular}
\end{table}

%% file: tables/noise_normalization_libero.tex
\begin{table}[t]
\centering
\caption{\textbf{Initial-noise normalization on LIBERO.} Success rates (\%) are mean $\pm$ seed SD. Normalized divides each action position's correction energy by its squared initial-noise magnitude; the execution rule is otherwise unchanged. Overall equally weights the four suites. Bold marks the highest mean within each backbone and column.}
\label{tab:noise-execution}
\small
\setlength{\tabcolsep}{3pt}
\renewcommand{\arraystretch}{1.08}
\resizebox{\linewidth}{!}{%
\begin{tabular}{@{}llccccc@{}}
\toprule
Benchmark / backbone & Energy & Spatial & Object & Goal & Long & Overall \\
\midrule
LIBERO / $\pi_0$ & Original & $\boldsymbol{96.87 \pm 1.14}$ & $\boldsymbol{97.67 \pm 0.95}$ & $\boldsymbol{94.93 \pm 1.17}$ & $\boldsymbol{82.07 \pm 1.47}$ & $\boldsymbol{92.88 \pm 0.31}$\\
 & Normalized & $92.40 \pm 1.44$ & $93.60 \pm 2.43$ & $91.47 \pm 4.77$ & $80.53 \pm 1.29$ & $89.50 \pm 1.32$\\
\midrule
LIBERO / $\pi_{0.5}$ & Original & $\boldsymbol{99.33 \pm 0.23}$ & $\boldsymbol{99.33 \pm 0.23}$ & $\boldsymbol{98.00 \pm 0.69}$ & $\boldsymbol{95.07 \pm 2.01}$ & $\boldsymbol{97.93 \pm 0.71}$\\
 & Normalized & $99.20 \pm 0.40$ & $97.60 \pm 0.69$ & $97.33 \pm 0.61$ & $91.60 \pm 1.83$ & $96.43 \pm 0.25$\\
\midrule
LIBERO / GR00T & Original & $93.60 \pm 0.00$ & $\boldsymbol{98.67 \pm 0.61}$ & $\boldsymbol{96.80 \pm 0.80}$ & $\boldsymbol{93.07 \pm 2.27}$ & $\boldsymbol{95.53 \pm 0.61}$\\
 & Normalized & $\boldsymbol{94.53 \pm 1.15}$ & $96.67 \pm 0.46$ & $96.67 \pm 0.61$ & $90.13 \pm 0.83$ & $94.50 \pm 0.30$\\
\bottomrule
\end{tabular}
}
\end{table}

%% file: tables/noise_normalization_robocasa.tex
\begin{table}[t]
\centering
\caption{\textbf{Initial-noise normalization on RoboCasa with $\pi_{0.5}$.} Success rates (\%) are mean $\pm$ seed SD. Both variants use the same 12 randomly selected tasks (three per task group) as the reference comparison, with 25 episodes per task and seed and unchanged execution bounds. This reduced evaluation accounts for the control's difference from the main 28-task result. Queries are normalized per 100 environment steps. Bold marks the highest mean success rate.}
\label{tab:noise-execution-robocasa}
\small
\setlength{\tabcolsep}{3pt}
\renewcommand{\arraystretch}{1.08}
\begin{tabular}{@{}lcc@{}}
\toprule
Energy & Success (\%) & Queries /100 steps \\
\midrule
Original late correction & $\boldsymbol{48.89 \pm 3.06}$ & 5.87 \\
Normalized late correction & $46.94 \pm 1.27$ & 6.27 \\
\bottomrule
\end{tabular}
\end{table}

%% file: tables/robocasa_denoising_window_ablation.tex
\begin{table}[t]
\centering
\caption{\textbf{Effect of the denoising window on RoboCasa.} Success rates (\%) are mean $\pm$ sample SD across three seeds, with 50 episodes per task and seed. All variants retain ten denoising updates; only the interval for accumulating correction energy changes. Normalized time $\tau$ runs from noise ($0$) to actions ($1$). \textbf{Bold} marks the highest mean per column.}
\label{tab:robocasa-denoising-window-ablation}
\small
\setlength{\tabcolsep}{3.5pt}
\begin{tabular}{@{}lcrrrrr@{}}
\toprule
& & \multicolumn{5}{c}{Success Rate (\%)} \\
\cmidrule(lr){3-7}
Window & Time range & Relocation & Container & Rotation & Button & Overall \\
\midrule
Late-3 & $[0.7,1]$ & \robocasaresult{60.31}{1.67} & \robocasaresult{61.43}{0.83} & \robocasaresult{44.76}{0.82} & \robocasaresult{26.35}{1.19} & \robocasaresult{48.21}{0.24} \\
Late-5 (Ours) & $[0.5,1]$ & \robocasaresult{61.52}{2.92} & \robocasaresult{61.33}{0.66} & \robocasaresult{44.95}{2.46} & \robocasaresult{\textbf{30.67}}{4.36} & \robocasaresult{\textbf{49.62}}{1.20} \\
Late-7 & $[0.3,1]$ & \robocasaresult{\textbf{61.91}}{2.17} & \robocasaresult{58.42}{1.10} & \robocasaresult{45.56}{0.72} & \robocasaresult{30.64}{1.38} & \robocasaresult{49.13}{0.89} \\
Full-10 & $[0,1]$ & \robocasaresult{60.00}{1.78} & \robocasaresult{\textbf{61.81}}{1.86} & \robocasaresult{\textbf{47.62}}{3.06} & \robocasaresult{25.71}{1.03} & \robocasaresult{48.79}{0.87} \\
\bottomrule
\end{tabular}
\end{table}

%% file: sections/16_empirical_action_uncertainty.tex
\section{Action Uncertainty in a Trained VLA}
\label{sec:kpe-uncertainty-empirical}

\paragraph{Sampling.}
We analyze 237 observations from 60 reference episodes across 20 RoboCasa tasks, with five tasks per task group and three evaluation seeds per task. Holding the images, robot state, and instruction fixed, we vary only the initial noise. For each of the 50 action positions, we estimate uncertainty from the sample standard deviation of each normalized action coordinate over 32 generations, averaged across the 12 active coordinates. We measure correction KPE from one pre-selected, separate generation, summing energy over the final five of ten denoising intervals after subtracting the full-path mean velocity. Thus, the energy sample is independent of the samples used to estimate uncertainty. Repeated generation is used only for this analysis; KPE-AC uses energy from a single generation to select the execution horizon.

\begin{figure}[!t]
    \centering
    \includegraphics[width=\textwidth]{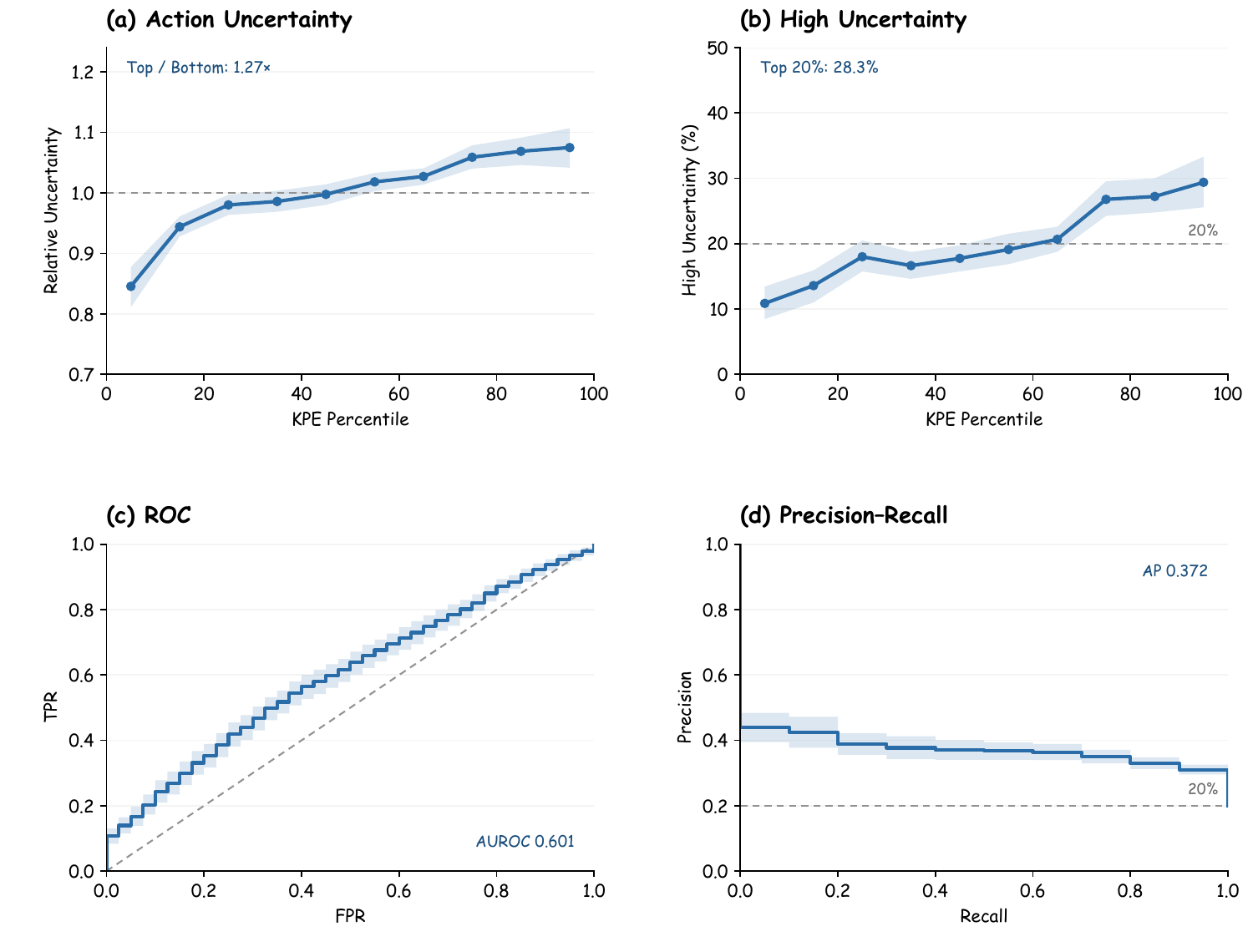}
    \caption{\textbf{Single-generation KPE and action uncertainty.} (a) Relative uncertainty across energy deciles. (b) Frequency of high-uncertainty actions within each decile. (c,d) ROC and precision--recall curves for identifying these actions. Uncertainty is estimated from 32 independent generations. Shading denotes pointwise 95\% task-bootstrap confidence intervals.}
    \label{fig:correction-kpe-uncertainty}
\end{figure}

\paragraph{Energy and Action Variability.}
Figure~\ref{fig:correction-kpe-uncertainty} tests whether this single-generation signal identifies actions with greater variability across independent predictions. In (a), we sort the 50 action positions by energy into ten equally sized groups and divide their uncertainty by its observation mean. A value above one therefore indicates greater uncertainty than the observation's average. In (b), we define high-uncertainty actions as the ten positions with the largest reference uncertainty and report their frequency within each energy group. Their overall prevalence is 20\%. The annotations compare uncertainty in the highest and lowest energy deciles and report the high-uncertainty fraction among the top 20\% of energy. These quantiles are used to analyze the signal, separately from the horizon-selection threshold in Section~\ref{sec:kpe_chunking}.

\paragraph{Detecting High-Uncertainty Actions.}
Figure~\ref{fig:correction-kpe-uncertainty}(c) and (d) sweep the energy threshold to assess how well KPE ranks high-uncertainty positions above the remaining positions. The ROC curve plots the true positive rate (TPR) against the false positive rate (FPR); its diagonal represents random ranking. The precision--recall curve measures the fraction of selected positions that have high uncertainty and the fraction of all high-uncertainty positions recovered. AP denotes average precision, computed as the non-interpolated area under this curve. The horizontal references in (b) and (d) mark the 20\% positive prevalence.

\paragraph{Analysis.}
We compute each curve and metric within an observation, then average across observations within episodes, episodes within tasks, and tasks within each task group, assigning equal weight to each group. Shading shows pointwise 95\% confidence intervals from 10,000 bootstrap resamples of whole tasks within groups. Action positions from the same observation are kept together rather than treated as independent trials. Higher-energy positions show greater action variability and contain high-uncertainty actions more often. Selecting the top 20\% of energy increases their fraction from 20.0\% to 28.3\%. The AUROC is 0.601, with a 95\% confidence interval of $[0.575,0.626]$, above the random-ranking reference of 0.5. Together, these results show that the relationship extends beyond a rank correlation: energy from a single generation helps identify where independent action predictions vary more. This supports using late-correction KPE to compare uncertainty within a chunk. The analysis measures conditional action variability; the effect on task success is evaluated in our manipulation experiments.

%% file: sections/10_kpe_raw_correction_analysis.tex
\begingroup
\setlength{\intextsep}{6pt}
\setlength{\textfloatsep}{6pt}
\setlength{\floatsep}{8pt}
\setlength{\abovecaptionskip}{4pt}
\section{Detailed Comparison of Raw and Correction KPE}
\label{sec:matched-kpe-analysis}

We compare raw and correction KPE for ten RoboCasa episodes to show the individual examples behind the average in Figure~\ref{fig:kpe_analysis}. For each example, both measures are computed from the same action chunk and denoising trajectory. The only difference is whether the mean velocity over the full trajectory is subtracted. Figures~\ref{fig:matched-kpe-01}--\ref{fig:matched-kpe-05} each show two examples, with correction KPE on the left and raw KPE on the right for each task.

\paragraph{Energy Computation.}
For action $i$ and a denoising interval starting at $\tau$, we compute
\begin{equation}
    e^{\mathrm{raw}}_{i}(\tau)=\tfrac{1}{2}\lVert\mathbf{v}_{i}^{\tau}\rVert_2^2\Delta\tau,
    \qquad
    e^{\mathrm{corr}}_{i}(\tau)=\tfrac{1}{2}\lVert\mathbf{v}_{i}^{\tau}-\bar{\mathbf{v}}_i\rVert_2^2\Delta\tau,
    \label{eq:matched-kpe-cells}
\end{equation}
where $\bar{\mathbf{v}}_i$ is the mean velocity over the full trajectory and $\Delta\tau=0.1$. Each column in a heatmap corresponds to a future action, and each row to a denoising interval. The vertical axis uses solver time $s=1-\tau$, decreasing from $1$ (noise) at the top to $0$ (actions) at the bottom. The red line at $s=0.5$ separates the early and late halves. All twenty heatmaps use the same logarithmic color scale to show energy values. Figure~\ref{fig:kpe_analysis} instead shows normalized energy shares.

\paragraph{Energy During Denoising.}
For a given action, raw KPE often changes slightly across denoising steps, producing vertical bands of similar color. Correction KPE shows clearer differences across both actions and denoising steps. In the lower halves of the correction plots, larger values indicate deviations from the mean velocity that remain late in generation. For example, \texttt{TurnOnStove} requires careful gripper positioning to turn a stove knob. In Figure~\ref{fig:matched-kpe-05} (right pair), correction KPE shows clear differences between future actions during late denoising, while raw KPE remains relatively uniform across denoising steps. These patterns are less apparent in raw KPE, supporting the use of correction KPE to examine how individual actions are generated. Table~\ref{tab:robocasa-kpe-signal-ablation} compares task success when using the two energy measures for horizon selection.

\begin{figure}[!htbp]
    \centering
    \includegraphics[width=\textwidth]{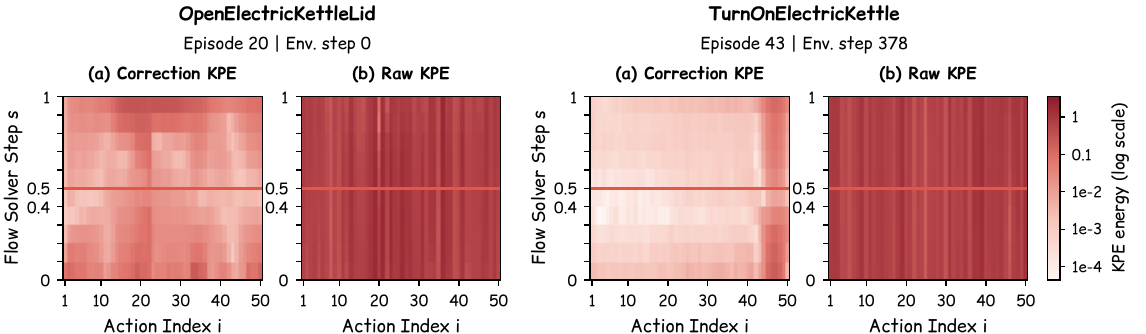}
    \caption{\raggedright \textbf{Raw and correction KPE.} \texttt{OpenElectricKettleLid} (left pair) and \texttt{TurnOnElectricKettle} (right pair). Each pair compares (a) correction KPE and (b) raw KPE for the same action chunk.}
    \label{fig:matched-kpe-01}
\end{figure}

\begin{figure}[!htbp]
    \centering
    \includegraphics[width=\textwidth]{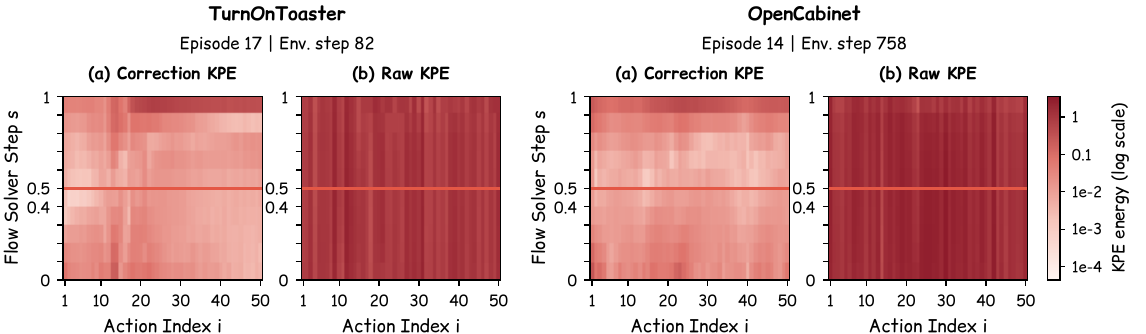}
    \caption{\raggedright \textbf{Raw and correction KPE.} \texttt{TurnOnToaster} (left pair) and \texttt{OpenCabinet} (right pair). Each pair compares (a) correction KPE and (b) raw KPE for the same action chunk.}
    \label{fig:matched-kpe-02}
\end{figure}

\begin{figure}[!htbp]
    \centering
    \includegraphics[width=\textwidth]{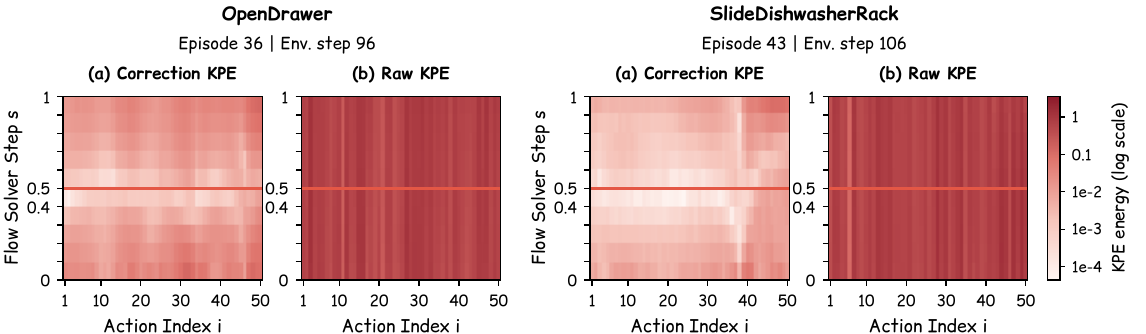}
    \caption{\raggedright \textbf{Raw and correction KPE.} \texttt{OpenDrawer} (left pair) and \texttt{SlideDishwasherRack} (right pair). Each pair compares (a) correction KPE and (b) raw KPE for the same action chunk.}
    \label{fig:matched-kpe-03}
\end{figure}

\begin{figure}[!htbp]
    \centering
    \includegraphics[width=\textwidth]{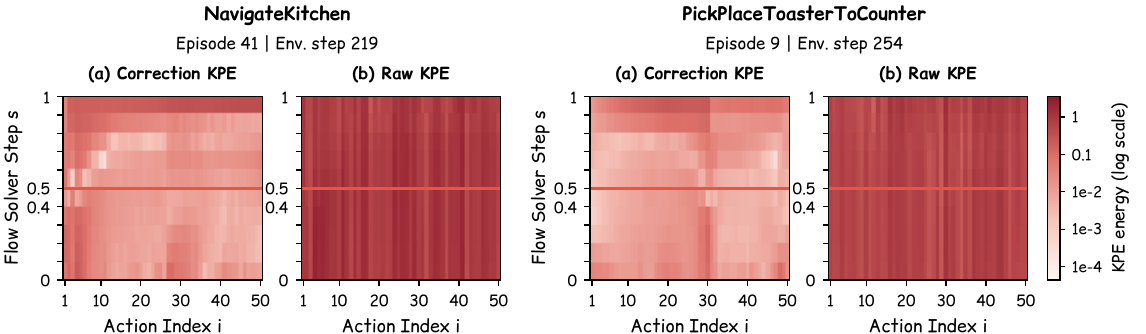}
    \caption{\raggedright \textbf{Raw and correction KPE.} \texttt{NavigateKitchen} (left pair) and \texttt{PickPlaceToasterToCounter} (right pair). Each pair compares (a) correction KPE and (b) raw KPE for the same action chunk.}
    \label{fig:matched-kpe-04}
\end{figure}

\begin{figure}[!htbp]
    \centering
    \includegraphics[width=\textwidth]{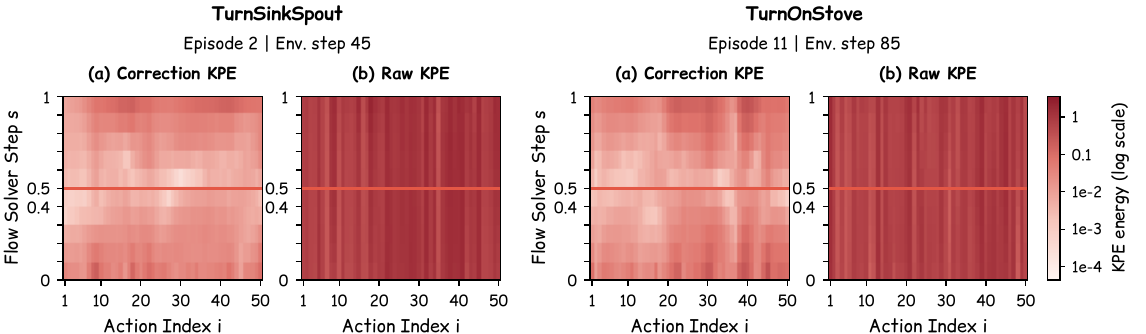}
    \caption{\raggedright \textbf{Raw and correction KPE.} \texttt{TurnSinkSpout} (left pair) and \texttt{TurnOnStove} (right pair). Each pair compares (a) correction KPE and (b) raw KPE for the same action chunk.}
    \label{fig:matched-kpe-05}
\end{figure}
% \clearpage
\endgroup

%% file: sections/09_qualitative_results.tex
\begingroup
\setlength{\intextsep}{6pt}
\setlength{\textfloatsep}{6pt}
\setlength{\floatsep}{6pt}
\setlength{\abovecaptionskip}{4pt}
\section{Qualitative Rollouts on RoboCasa}
\label{sec:additional-qualitative-results}

Figures~\ref{fig:qualitative-coffee-setup-mug}--\ref{fig:qualitative-open-cabinet} extend the main-text example to six selected successful rollouts covering object placement, cabinet opening, stove control, and appliance activation. Each figure aligns observations with the KPE candidate horizon (orange) and the executed horizon after CCC adjustment (blue). The gap between the curves shows how much cross-chunk disagreement shortens the candidate. Stage labels describe the observed motion and are provided only to help read the figures.

Across these examples, some parts follow the expected pattern of longer execution during sustained motion and shorter prefixes near alignment or contact. Other parts contain repeated shortening and lengthening within the same stage. KPE-AC responds to the current generation and its agreement with the previous plan, so a single stage need not have one characteristic horizon. All displayed rollouts reach their task goals despite this variation. Together, they illustrate how changing execution lengths accompany successful manipulation across different tasks, complementing the aggregate success rates in Table~\ref{tab:robocasa-success-n50}.

\begin{figure}[!htbp]
    \centering
    \begin{minipage}[t]{0.49\textwidth}
        \centering
        \includegraphics[width=\linewidth]{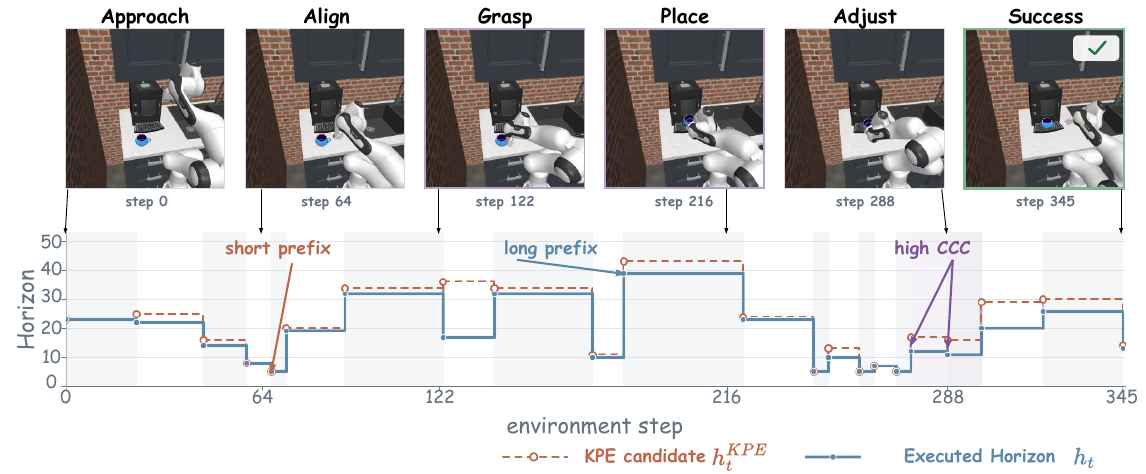}
        \caption{KPE-AC horizon adaptation during a \texttt{CoffeeSetupMug} rollout in RoboCasa.}
        \label{fig:qualitative-coffee-setup-mug}
    \end{minipage}\hfill
    \begin{minipage}[t]{0.49\textwidth}
        \centering
        \includegraphics[width=\linewidth]{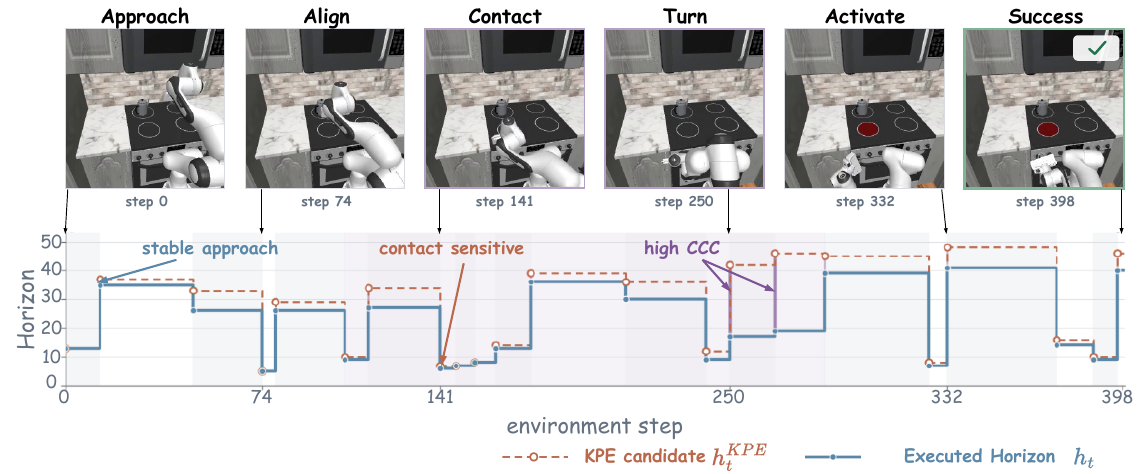}
        \caption{KPE-AC horizon adaptation during a \texttt{TurnOnStove} rollout in RoboCasa.}
        \label{fig:qualitative-turn-on-stove}
    \end{minipage}
\end{figure}

\begin{figure}[!htbp]
    \centering
    \begin{minipage}[t]{0.49\textwidth}
        \centering
        \includegraphics[width=\linewidth]{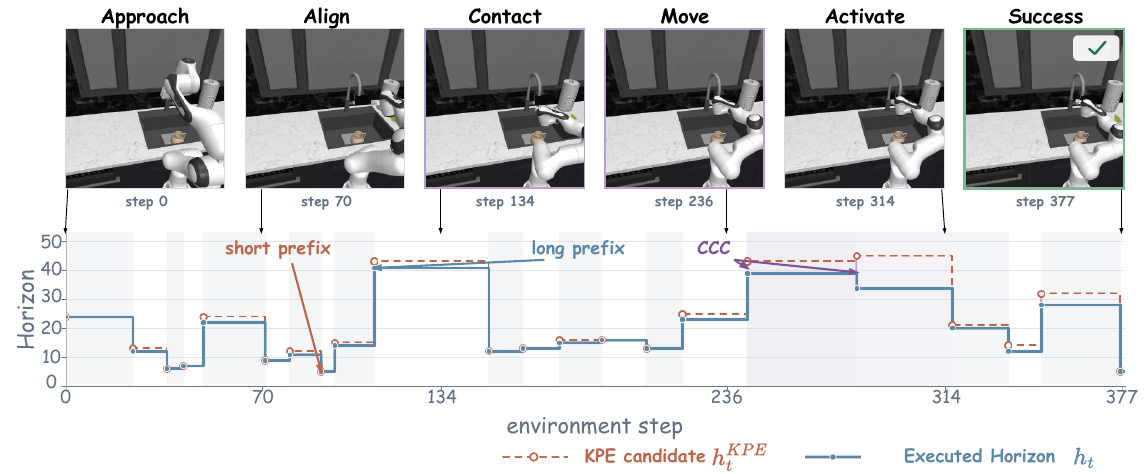}
        \caption{KPE-AC horizon adaptation during a \texttt{TurnOnSinkFaucet} rollout in RoboCasa.}
        \label{fig:qualitative-counter-to-cabinet}
    \end{minipage}\hfill
    \begin{minipage}[t]{0.49\textwidth}
        \centering
        \includegraphics[width=\linewidth]{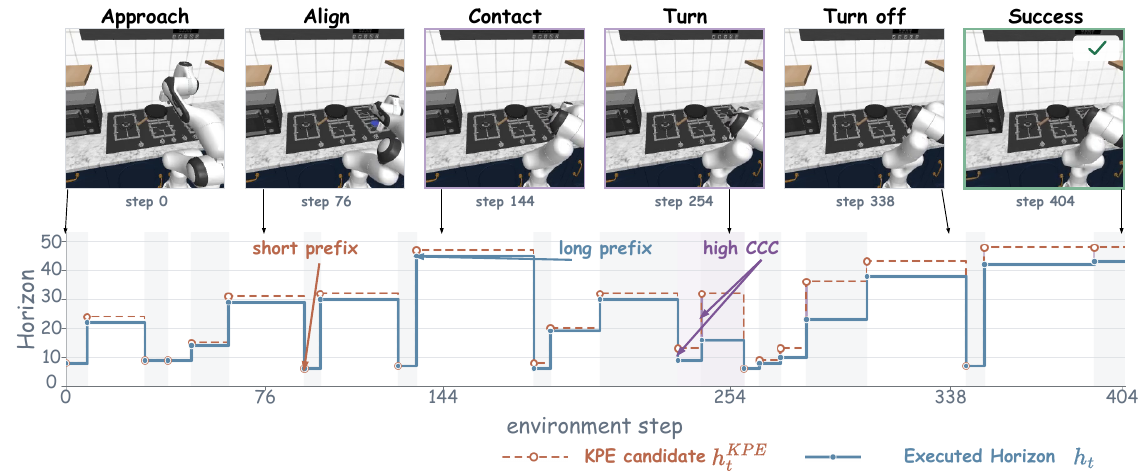}
        \caption{KPE-AC horizon adaptation during a \texttt{TurnOffStove} rollout in RoboCasa.}
        \label{fig:qualitative-turn-off-stove}
    \end{minipage}
\end{figure}

\begin{figure}[!htbp]
    \centering
    \begin{minipage}[t]{0.49\textwidth}
        \centering
        \includegraphics[width=\linewidth]{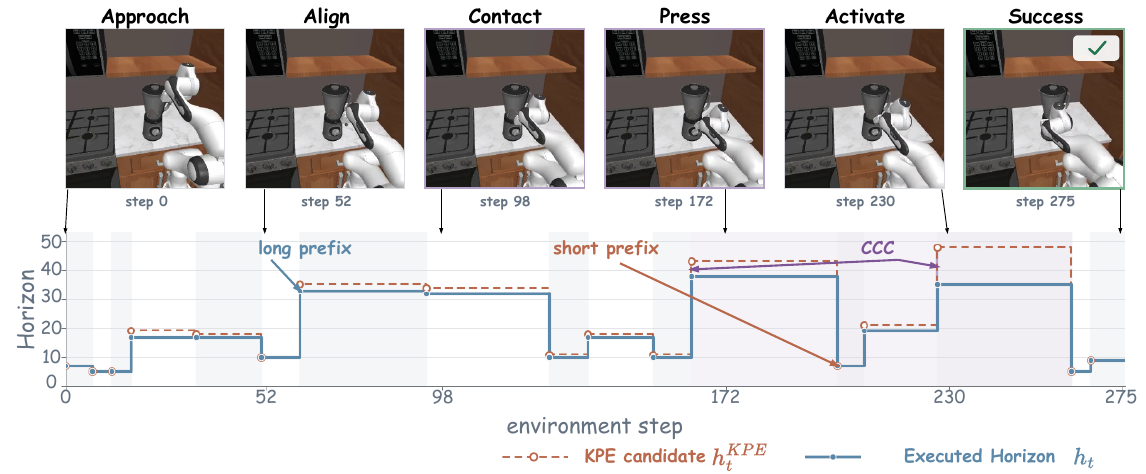}
        \caption{KPE-AC horizon adaptation during a \texttt{TurnOnBlender} rollout in RoboCasa.}
        \label{fig:qualitative-turn-on-blender}
    \end{minipage}\hfill
    \begin{minipage}[t]{0.49\textwidth}
        \centering
        \includegraphics[width=\linewidth]{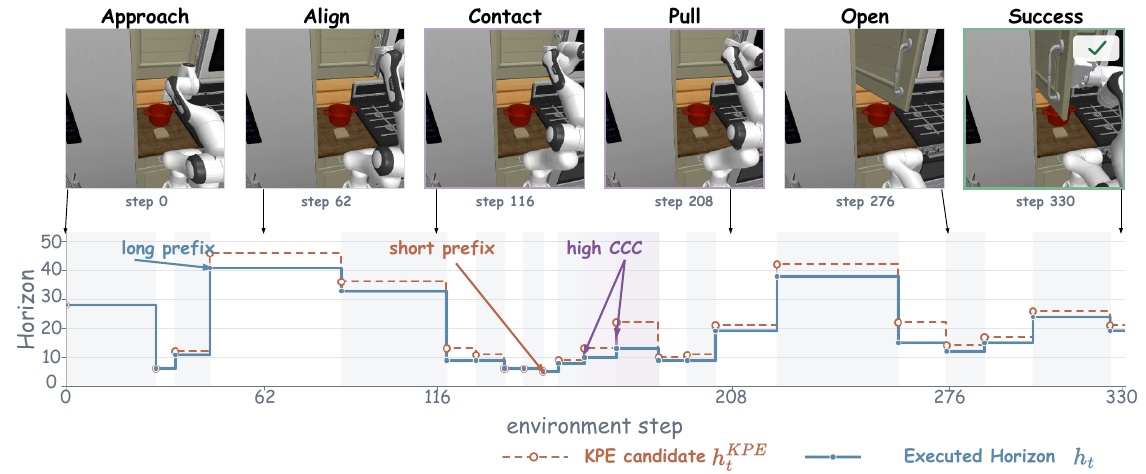}
        \caption{KPE-AC horizon adaptation during an \texttt{OpenCabinet} rollout in RoboCasa.}
        \label{fig:qualitative-open-cabinet}
    \end{minipage}
\end{figure}
\endgroup

\FloatBarrier

%% file: sections/13_real_world_qualitative.tex
\begingroup
\raggedbottom
\setlength{\intextsep}{6pt}
\setlength{\textfloatsep}{6pt}
\setlength{\floatsep}{6pt}
\setlength{\abovecaptionskip}{4pt}
\section{Real-World Experiments}
\label{sec:realworld-task-images}

The real-world experiments examine adaptive execution under two manipulation requirements: placing different instructed objects into a receptacle and placing an object at a specified position and orientation. This appendix details the shared training and evaluation conditions and illustrates successful execution with paired camera views.

\paragraph{Training and Evaluation.}
Each task uses a separate $\pi_{0.5}$ policy fine-tuned on 48 demonstrations, with 12 additional demonstrations held out for validation. Training uses an effective batch size of eight for 7,000 optimizer steps, and all execution methods use the 6,000-step checkpoint. Within a task, the checkpoint, observation inputs, control rate, and timeout are shared. Thus, the comparisons in Table~\ref{tab:realworld-results} vary the execution strategy while retaining the learned manipulation policy. We compare KPE-AC with fixed execution horizons $h\in\{10,30,50\}$ and AutoHorizon. All methods use the same task-specific checkpoint, evaluation layouts, and number of trials.

For T1, each object (banana, box, and beans) is evaluated in ten layouts with varied object positions and distractors, with two trials per layout. This gives 20 trials per object and 60 per method. For T2, we evaluate three orientations ($-30^\circ$, $0^\circ$, and $+30^\circ$) twice at each location. Four locations used for training form the ID set (24 trials per method), while two locations excluded from training form the OOD set (12 trials per method). Success requires the target condition to remain satisfied after release. Success rates pool all trials within each task: T1 gives equal weight to the three objects, while T2 weights the ID rate twice as heavily as the OOD rate. This aggregation preserves each trial's equal contribution to the reported task success.

\paragraph{Qualitative Behavior.}
Figures~\ref{fig:realworld-t1-rollouts} and~\ref{fig:realworld-t2-rollouts} show selected successful rollouts: the robot maintains its grasp during transport and aligns the object with the destination before release, including from a held-out initial object position. Across all trials, KPE-AC achieves the highest observed success rate among the three fixed horizons and AutoHorizon for every T1 object and both T2 location sets (Table~\ref{tab:realworld-results}). The best fixed horizon varies with the object and location split, whereas KPE-AC uses the same selection rule. The paired images illustrate successful manipulation; the aggregate comparisons establish the performance differences among execution methods. Each example presents paired front and wrist views at ten corresponding times from left to right. The wrist views show gripper alignment in detail and are rotated and cropped for display; T1 uses recorded video frames and T2 uses saved camera observations.

\begin{figure}[!htbp]
    \centering
    \includegraphics[width=\textwidth]{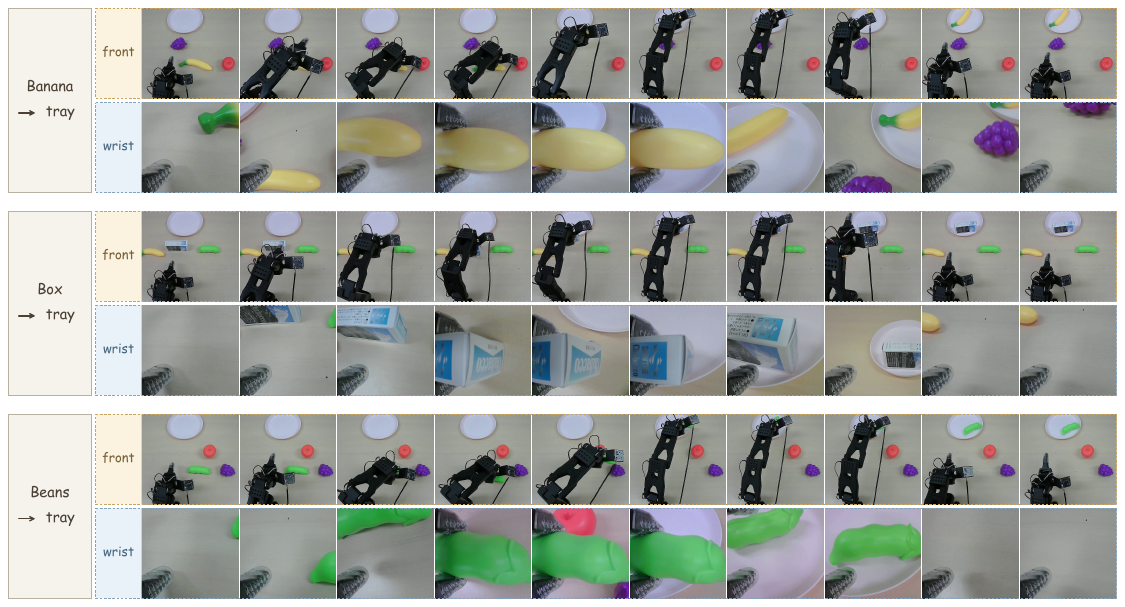}
    \caption{\textbf{Successful Pick-and-Place (T1) rollouts on SO-101.} From top to bottom, KPE-AC places the banana, box, and beans in the target tray. The paired views show the approach, grasp, transport, and release of the instructed object among distractors.}
    \label{fig:realworld-t1-rollouts}
\end{figure}

\begin{figure}[!htbp]
    \centering
    \includegraphics[width=\textwidth]{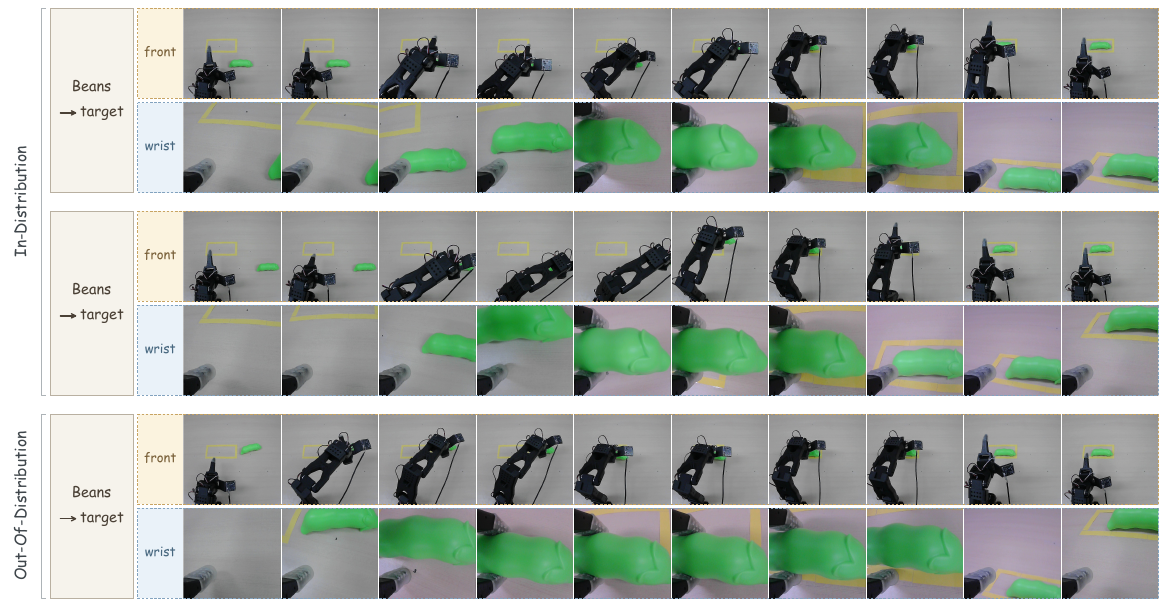}
    \caption{\textbf{Successful Target Placement (T2) rollouts on SO-101.} KPE-AC places the beans inside the yellow marked rectangle. The first two examples start at training locations (In-Distribution); the last starts at a held-out location (Out-Of-Distribution), illustrating successful execution under the spatial split defined in Section~\ref{sec:realworld-results}.}
    \label{fig:realworld-t2-rollouts}
\end{figure}
% \clearpage
\endgroup

%% file: sections/15_limitations.tex
\section{Limitations and Future Work}
\label{sec:limitations}

KPE-AC is designed for flow-based VLA policies and requires access to intermediate velocities during action generation. Extending it to other generators requires suitable internal signals and a better understanding of their connection to action uncertainty beyond the Gaussian setting studied here. Future work could examine whether diffusion updates or autoregressive confidence signals provide comparable guidance for execution.

The gain over the strongest tested fixed horizon on RoboCasa is modest, although KPE-AC achieves it without searching for a fixed length. Its larger gains over adaptive baselines also involve a trade-off between success and inference demand: it avoids AAC's multiple generations but queries the policy more often than AutoHorizon. Incorporating inference cost into horizon selection could help adapt this trade-off to different deployment budgets.

Our method also focuses on horizon selection and leaves the generated actions unchanged, so its effectiveness depends on the capabilities of the underlying policy. Execution remains open-loop between queries, preventing a response to unexpected scene changes until the next observation. Combining horizon selection with feedback during execution and action refinement could help address these limitations. Such extensions should be evaluated on a broader range of tasks and disturbances, since our real-world study covers two tasks with limited trials.